\pdfoutput=1
\documentclass[10pt,letterpaper,twocolumn]{article}
\usepackage[T1]{fontenc}
\usepackage{times,microtype,booktabs,xcolor}
\usepackage[letterpaper,textwidth=6.75in,textheight=9in,top=1in,
            columnsep=0.25in,headheight=12pt,headsep=8pt]{geometry}
\usepackage{fancyhdr,algorithm,algorithmic,caption}
\usepackage[authoryear,round]{natbib}
\setcitestyle{yysep={;}}
\usepackage{amsmath,amssymb,mathtools,amsthm}
\usepackage{xurl,aliascnt}
\usepackage{hyperref}

\usepackage[capitalize,noabbrev,nameinlink]{cleveref}

\newcommand{\papertitle}{A Proper SQ PTAS for Agnostic Learning of Arbitrarily Biased ReLUs}
\title{\papertitle}
\author{Zhengyang Liu \and Zihe Wang \and Yonglei Yan}
\date{}
\definecolor{linkblue}{rgb}{0,0.08,0.45}
\hypersetup{
  pdftitle={\papertitle},
  pdfauthor={Zhengyang Liu, Zihe Wang, Yonglei Yan},
  pdfsubject={Agnostic learning of ReLU networks and halfspaces under Gaussian marginals},
  pdfkeywords={agnostic learning, proper learning, Gaussian marginals, rectified linear units, statistical queries, halfspaces},
  colorlinks=true,allcolors=linkblue,bookmarksnumbered=true,pdfpagemode=UseNone
}

\renewcommand{\small}{\fontsize{9}{10}\selectfont}

\makeatletter
\renewcommand{\@listi}{\leftmargin\leftmargini}
\renewcommand{\@seccntformat}[1]{\csname the#1\endcsname.\nobreakspace}
\renewcommand{\section}{\@startsection{section}{1}{0pt}{-.12in}{.02in}{\large\bfseries\raggedright}}
\renewcommand{\subsection}{\@startsection{subsection}{2}{0pt}{-.10in}{.01in}{\normalsize\bfseries\raggedright}}
\renewcommand{\subsubsection}{\@startsection{subsubsection}{3}{0pt}{-.08in}{.01in}{\normalsize\scshape\raggedright}}
\makeatother
\renewenvironment{abstract}
  {\centerline{\large\bfseries Abstract}\vspace{-.12in}\begin{quote}}
  {\par\end{quote}\vskip .12in}
\newcommand{\contact}[1]{\href{mailto:#1}{\texttt{#1}}}
\newcommand{\preprinttitle}{%
  \begingroup
  \centering
  \setlength{\parskip}{0pt}%
  \hrule height 1pt
  \vspace{.26in}%
  {\Large\bfseries\papertitle\par}
  \vspace{.25in}%
  \hrule height 1pt
  \vspace{.28in}%
  \begin{tabular*}{\linewidth}{@{\extracolsep{\fill}}ccc@{}}
    \large\textbf{Zhengyang Liu} & \large\textbf{Zihe Wang} & \large\textbf{Yonglei Yan}\\[5pt]
    Beijing Institute of Technology & Renmin University of China & Beijing Institute of Technology\\[3pt]
    \contact{zhengyang@bit.edu.cn} & \contact{wang.zihe@ruc.edu.cn} & \contact{yanyonglei@bit.edu.cn}
  \end{tabular*}\par
  \vspace{.34in}%
  \endgroup
}
\newcommand{\R}{\mathbb R}
\newcommand{\E}{\mathbb E}
\newcommand{\1}{\mathbf 1}
\newcommand{\stat}{\mathrm{STAT}}
\newcommand{\tr}{\operatorname{tr}}

\newcommand{\clip}{\operatorname{clip}}
\newcommand{\tail}{\overline\Phi}

\theoremstyle{plain}
\newtheorem{theorem}{Theorem}[section]
\newaliascnt{lemma}{theorem}
\newtheorem{lemma}[lemma]{Lemma}
\aliascntresetthe{lemma}
\newaliascnt{corollary}{theorem}

\aliascntresetthe{corollary}
\newaliascnt{proposition}{theorem}

\aliascntresetthe{proposition}
\theoremstyle{definition}
\newaliascnt{definition}{theorem}
\newtheorem{definition}[definition]{Definition}
\aliascntresetthe{definition}
\Crefname{algorithm}{Algorithm}{Algorithms}

\newcommand{\Opt}{\mathrm{OPT}}
\newcommand{\eps}{\varepsilon}
\newcommand{\F}{\mathcal F}
\newcommand{\A}{\mathcal A}
\newcommand{\op}{\mathrm{op}}
\newcommand{\Id}{\mathrm{Id}}
\newcommand{\Lip}{\operatorname{Lip}}
\newcommand{\ran}{\operatorname{range}}
\newcommand{\poly}{\operatorname{poly}}

\newcommand{\N}{\mathcal N}
\newcommand{\B}{\mathcal B}
\newcommand{\EE}{\mathcal E}
\newcommand{\cT}{\mathcal T}
\newcommand{\cM}{\mathcal M}
\newcommand{\sgn}{\operatorname{sign}}
\newcommand{\ar}{T_{\rm arith}}
\newcommand{\ind}[1]{\mathbf{1}_{\{#1\}}}
\newenvironment{proofsketch}[1][]{%
  \begin{proof}[Proof sketch#1]}{\end{proof}}
\begin{document}
\twocolumn[\preprinttitle]
\thispagestyle{plain}
\begin{abstract}
We give a proper polynomial-time approximation scheme (PTAS) in the statistical query (SQ) model for arbitrarily biased ReLU networks under standard Gaussian inputs. Fix an architecture with a fully connected first layer. For any fixed $\eta>0$, we achieve mean squared error at most $(1+\eta)\Opt+\eps$, where $\Opt$ is the best error with the same architecture and weight bounds. We need only a known second moment bound on the labels. Weighting conditional moments by squared error reveals directions hidden by rare activations. We also obtain the optimal SQ tolerance in fixed dimension and a proper SQ PTAS for general halfspaces.
\end{abstract}

\section{Introduction}
When memory or prediction time limits the size of a network, the best predictor of that architecture is a natural benchmark. Yet even for a single rectified linear unit (ReLU), a constant predictor can come within a fixed factor of this benchmark while ignoring the input.

Under Gaussian inputs, \citet{guo2025} learn a ReLU with arbitrary bias in polynomial time with mean squared error at most $C\Opt+\eps$. Here $\Opt$ is the best ReLU error, $C>1$ is fixed and $\eps$ is an additive error. Adding independent mean-zero noise raises both $\Opt$ and the best constant error by its variance. Their gap stays fixed, but the allowance $(C-1)\Opt$ can grow to cover it.

Removing that allowance rules out polynomial cost in the statistical query (SQ) model \citep{sq2020,optimal2021}. Each query estimates the mean of a bounded function of the input and label to a specified tolerance. Our goal is to reduce the factor to $1+\eta$ for any fixed $\eta>0$ while keeping the network architecture unchanged.

A large negative bias can concentrate the entire gain on a rare activation event. A bounded query changes little on such an event even when the squared error changes substantially. This creates a difficulty for algorithms that look for directions by comparing conditional moments across groups of inputs. Weighting by group probability, as in \citet{mim}, can give the most informative group very little influence.

We instead weight each group by its share of squared error. This makes rare but costly errors visible. It also amplifies large moments in irrelevant directions. If we tried every direction suggested by every group, the number of choices at each step could grow with the accuracy required. Even at logarithmic depth, the resulting search tree could be too large for a PTAS. Our main technical step is to combine all groups into a single list of constant size. We can then try every direction on the list and still afford to fit a network after each update.

\subsection{Main Results}
Let $X$ be standard Gaussian in $d$ dimensions. For regression, assume $\E Y^2\le\bar B$ and write $R(h)=\E[(Y-h(X))^2]$, $\Opt=\inf_{h\in\F}R(h)$.
\begin{list}{\arabic{enumi}.}{%
  \usecounter{enumi}%
  \setlength{\leftmargin}{2.5em}%
  \setlength{\topsep}{0pt}%
  \setlength{\partopsep}{0pt}%
  \setlength{\parsep}{\parskip}%
  \setlength{\itemsep}{0pt}%
}
\item \textbf{A Proper SQ PTAS for ReLU Networks.}\newline Fix an architecture with a fully connected first layer. Let $\F$ allow arbitrary biases and weight rows of norm at most $W$. For fixed $\eta>0$ and any $\eps>0$, we obtain
\begin{equation}\label{eq:goal}
 h\in\F,\qquad R(h)\le(1+\eta)\Opt+\eps .
\end{equation}
The query count, maximum inverse tolerance and running time are polynomial in $d,W,\bar B,1/\eps$. Thus we improve on every constant whose risk exceeds $\Opt$ by more than $\eta\Opt+\eps$.

\item \textbf{Optimal Query Precision.}\newline For fixed $d,\eta$ and $W,\bar B>0$, tolerance of order $\eps\log(1/\eps)$ suffices. A path through a ReLU from input to output makes this order necessary.
\item \textbf{A Proper SQ PTAS for General Halfspaces.}\newline For arbitrary binary labels we achieve error at most $(1+\eta)\Opt_{\rm cls}+\eps$, where $\Opt_{\rm cls}$ is the best classification error over all halfspaces. We allow any threshold, with exponent $O(1/\eta^2)$ in $d$ independent of $\eps$.

\end{list}

\subsection{Technical Overview}
A network with $r$ first-layer units uses at most $r$ input directions. Given their span, we could fit it by grid search in fixed dimension. Instead, we fit on a candidate subspace and use the residuals to find directions missing from it.

\textbf{A risk gap forces correlation.} Split the input into the coordinates $Z$ we use and the coordinates $G$ we still lack. Imagine taking a better network and replacing $G$ by an independent Gaussian draw. Fixing that draw turns the contribution of $G$ to each unit into a constant. The biases absorb these constants, so we now have a network using only $Z$. It cannot outperform the best fit on $Z$.

Averaging preserves the prediction law given $Z$ but breaks the conditional dependence on the label. Thus the squared predictions cancel in the risk difference. Let $F_*$ be the prediction change on restoring $G$ and $U$ the label minus our fit. Since $\E[F_*\mid Z]=0$, replacement costs $2\E[YF_*]=2\E[UF_*]$. We can query functions of $U$ even though the better network is unknown.

\textbf{Conditional moments reveal the correlation.} Group inputs with similar $Z$ and similar signed residuals $U$. Within each group $U$ is nearly constant, so the correlation depends on how replacement changes the average prediction. If $G$ still looked Gaussian in every group, these averages would barely change. Because only a few linear inequalities determine the activation pattern and whether the output exceeds a threshold, low-degree moments suffice to detect the change.

For a group with residual near $a\ne0$, measure the prediction change in units of $a$. The identity $aF_*=a^2(F_*/a)$ explains the weighting. A rare group with large errors can now matter as much as a common one.

\textbf{Two passes keep the list short.} A rare group may have large moments even in irrelevant directions. We first extract portions with bounded sums of squared moments. If too much correlation remains, we show that the remaining inputs must cluster far from the origin along a missing direction. High moments can then be enormous, but a second moment already detects the displacement. We try several scales so that a distant cluster cannot dominate the sum.

We add the contributions of both passes to one matrix of bounded trace. A constant share lies on the missing subspace. Its dimension is at most $r$, so among a constant number of leading eigenvectors at least one projects substantially onto that subspace. The learner cannot test which vector works. Instead, it tries each one in a separate branch. Along one branch the volume of the ellipsoid bounding the estimation errors shrinks geometrically. Thus logarithmic depth suffices.

\subsection{Related Work}

Conditional moments can reveal a Gaussian multi-index model's relevant subspace \citep{leap,mim}. Where \citet{mim} assume distinguishing moments and allow a piecewise constant predictor, we derive a moment difference from excess risk and fit a network at each node. Our partition builds on \citet{partition2026}. Other work treats realizable deep and narrow networks \citep{deep,narrow} and positive networks without biases \citep{positive}.

For a single neuron, polynomial approximation \citep{goel2019,relu2020,proper2021} and gradient methods \citep{frei2020,neuron2022,awasthi2023,wang2023sharpness} trade accuracy for time. SQ lower bounds quantify the cost of high accuracy \citep{functional2020,sq2020,optimal2021}. For a biased ReLU even constant-factor approximation separates general SQs from label correlations \citep{guo2025}.

The proper PTAS of \citet{proper2021} treats homogeneous halfspaces. For general halfspaces and their Boolean combinations, \citet{tikhonov2026} give additive guarantees.

\section{Preliminaries}\label{sec:pre}
\subsection{Notation}
Take $X\sim\gamma_d=\N(0,\Id_d)$ with identity matrix $\Id_d$. For regression we use $R,\Opt,\bar B$ as above. In \Cref{eq:goal}, $0<\eta\le1$ sets the relative error and $\eps>0$ the additive error. Write $\rho$ for failure probability.

Write $u_+=\max(u,0)$ and $\1_D$ for the indicator of $D$. Use $\|\cdot\|$ for Euclidean norm, $\|\cdot\|_{\op},\|\cdot\|_{\rm F}$ for operator and Frobenius norms, and $\|g\|_p=(\E|g|^p)^{1/p}$ for random variables. Inner products are $u^\top v$ and $\langle f,g\rangle=\E[fg]$. We order symmetric matrices by quadratic forms ($\preceq$).

Write $\ran V$ for the column space of $V$ and $P_L$ for orthogonal projection onto $L$. Then $Z=P_LX$ and $G=P_{L^\perp}X$ are independent standard Gaussians on their subspaces in orthonormal coordinates. A $\delta$-net covers a set by radius-$\delta$ balls centered in the set.

For $N\sim\gamma_1$, write $\phi,\Phi,\tail$ for its density, distribution function and upper tail, and $p_t=\tail(t)$. Let $H_j$ be the degree-$j$ orthonormal Hermite polynomial and $H_\nu(x)=\prod_i H_{\nu_i}(x_i)$ for a multi-index $\nu$ of degree $|\nu|=\sum_i\nu_i$. We use two Gaussian identities \citep{odonnell2014}. The functions $H_\nu$ are orthonormal, and $H_j'=\sqrt j\,H_{j-1}$ for $j\ge1$.

We track query count $Q$, maximum inverse tolerance $\Lambda=\max_j1/\tau_j$ for query tolerances $\tau_j$, and arithmetic cost $\ar$. Constants $c,C>0$ may vary. We use $\lesssim,\asymp$ for bounds up to constant factors.

\subsection{The ReLU Network Class}\label{sec:networkclass}
\begin{definition}[Rectified Linear Unit {\citep{fukushima1969,nair2010}}]
A ReLU maps $x$ to $(w^\top x+b)_+$ for a weight vector $w$ and bias $b$.
\end{definition}
Fix an architecture $\A$ with a fully connected first layer of width $r$, ReLU hidden layers and a scalar affine output. Later layers may have fixed sparsity patterns. In the class $\F$ of networks with architecture $\A$, biases are unrestricted and every weight row, including the output row, has Euclidean norm at most $W$.
Thus the learner and its comparator obey the same constraints.

\subsection{Learning by Statistical Queries}
\begin{definition}[Agnostic Learning {\citep{haussler1992,kss1992}}]
For every admissible distribution and $\eps,\rho>0$, an agnostic learner outputs a predictor $h$ whose expected loss is at most $\eps$ above the infimum over $\F$, with probability at least $1-\rho$. Learning is proper if $h\in\F$.
\end{definition}
A proper polynomial-time approximation scheme (PTAS) achieves \Cref{eq:goal} at polynomial cost for each fixed $\eta$. Our learner accesses the data only through the following queries.
\begin{definition}[Statistical Query {\citep{kearns1993,feldman2017stat}}]
Given a measurable $\varphi:\R^d\times\R\to[-1,1]$ and tolerance $\tau>0$, the oracle $\stat(\tau)$ returns any $a$ with $|a-\E\varphi(X,Y)|\le\tau$.
\end{definition}
Upper bounds hold for every legal reply. We count real operations, comparisons, square roots and one evaluation per query. Lower bounds allow adaptive randomized learners succeeding with probability at least $2/3$ against every legal oracle.
\section{Learning on a Candidate Subspace}\label{sec:upper}
\Cref{alg:search} tries networks $\psi$ on $r$ inputs from a finite parameter grid. For each $\psi$, it seeks $V\in\R^{d\times r}$ with orthonormal columns making $\psi(V^\top X)$ accurate. Each start gives a space $L_0$ and a trial bound $b_0$ on $\|P_{L_0^\perp}V\|_{\op}$.

At each node $\widehat V$ estimates $V$ and $A$ bounds squared errors of column combinations. We fix accurate combinations. For the rest we try both tightening $A$ and correcting $\widehat V$ in separate children. Since $\Opt$ is unknown, we save every fit.

\begin{algorithm}[t]
\caption{Proper SQ Learning by Subspace Search}\label{alg:search}
\renewcommand{\algorithmiccomment}[1]{\hfill$\triangleright$ \textit{#1}}
\begin{algorithmic}[1]
\REQUIRE SQ access, architecture $\A$, bounds $W,\bar B$, errors $\eta,\eps$
\ENSURE A network in $\F$ satisfying \Cref{eq:goal}
\STATE Divide $Y$ and the output row bound by $D_0$
\STATE \textbf{if} $d\le 2r$ \textbf{then} fit $h$ on $\R^d$ and \textbf{return} $D_0 h$
\STATE $\mathcal H\gets\varnothing$, \quad $\zeta\gets\eta e/(1000\sqrt r)$
\FOR{each grid network $\psi$ and start $(L_0,b_0)$}
\STATE Start a tree with $\widehat V=0$ and $A=\Id_r$
\FOR{each node through depth $\lceil C\ell\rceil$}
\STATE Fix column combinations with error bound $\le\zeta$
\STATE $L\gets L_0+\ran\widehat V$ \COMMENT{Include all estimates}
\STATE Fit $h$ using $P_LX$ and add $h$ to $\mathcal H$
\STATE \textbf{if} at depth limit or all columns fixed \textbf{then} \mbox{\textbf{continue}}\par
\STATE Group inputs by $P_LX$ and residual $Y-h(X)$, using $b_0$ to set the residual cutoff
\STATE Combine the groups' moment matrices on $L^\perp$ into $\cM$, weighted by squared error
\STATE $\mathcal D\gets$ top $C$ eigenvectors of $\cM$ (all if fewer)
\item[] $\triangleright$ \textit{Errors in $\widehat V$ can also lie within $L$.}
\STATE Add an orthonormal basis of $L$ to $\mathcal D$
\FOR{each $\hat u$ in the unit sphere net}
\STATE Tighten $A$ along $\hat u$ in a new child
\ENDFOR
\FOR{each $v\in\mathcal D$ and each grid estimate $\hat g_v$ of the projected error with norm at least the cutoff}
\STATE In a new child, use $\hat g_v$ to correct $\widehat V$ along $v$ and update $A$
\ENDFOR
\ENDFOR
\ENDFOR
\STATE Estimate $R(h)-R(g)$ by $\widehat\Delta(h,g)$ for $h,g\in\mathcal H$ at $\alpha=\eta/(8+5\eta)$
\STATE Choose $h_*\in\arg\min_{h\in\mathcal H}\max_{g\in\mathcal H}\widehat\Delta(h,g)$
\STATE \textbf{return} $D_0h_*$ \COMMENT{Restore the original scale}
\end{algorithmic}
\end{algorithm}

For layer $j$ with $n_j$ rows, $\sqrt{n_j}W$ bounds its Frobenius norm. Let $K$ be the largest prefix product of these bounds, including the empty product. Thus all preactivations and outputs are $K$-Lipschitz. Set $\ell=\log(2/e)$, where
\[
D_0=\max(K,\sqrt{\bar B}),\quad e=\min\{\eps/D_0^2,1/2\}.
\]
Here $e$ is the normalized additive error. Constants may depend on $\A,\eta$.
\begin{theorem}\label{thm:network}
For the network class $\F$ in \Cref{sec:networkclass}, a deterministic SQ learner achieves \Cref{eq:goal} with
\[
\begin{aligned}
 Q,\ar &\le (2+d+W+\bar B+1/\eps)^C,\\
 \Lambda &\le \frac{C(1+d)^C}{e\ell}.
\end{aligned}
\]

If $d\log(2+\ell)\le\ell$, then $\Lambda\le C/(e\ell)$.
\end{theorem}
\begin{proofsketch}
On a branch tracking a near optimum, a poor fit forces a residual correlation. If the error bound is loose, we tighten it. Otherwise the correlation reveals a direction for correction. In either case one child has a smaller error ellipsoid, limiting the depth. \Cref{app:network} gives the full proof of \Cref{thm:network}.
\end{proofsketch}

\subsection{Comparing Networks at a Common Tolerance}\label{sec:compare}
We normalize $Y$ and the affine output layer by $D_0$, dividing risk by $D_0^2$. Until rescaling, $Y,\F,R,\Opt$ refer to these units. Now $\E Y^2\le1$, every network is 1-Lipschitz and additive error $e$ suffices.

Subtracting the losses of $h,g\in\F$ cancels $Y^2$, leaving $(h-g)(h+g-2Y)$. For grid networks we estimate $\|h-g\|_2^2+e$ within a factor of two by Gaussian integration over the joint first-layer span of dimension at most $2r$.
\begin{lemma}\label{lem:compare}
Given this estimate and $0<\alpha<1$, one query at tolerance $c_\alpha e\ell$ estimates $R(h)-R(g)$ to error at most $\alpha(R(h)+R(g)+e)$.
\end{lemma}
\begin{proofsketch}
We clip the product and rescale it to $[-1,1]$. The distance estimate sets the clipping level. Where $|h-g|$ is large, Gaussian concentration bounds the bias. Elsewhere the second moment of $h+g-2Y$ suffices. \Cref{app:compare} gives the full proof of \Cref{lem:compare}.
\end{proofsketch}

Set $\widehat\Delta(h,h)=0$. On a list $\mathcal H$, $\mathsf{Select}(\mathcal H,\alpha)$ minimizes $\max_g\widehat\Delta(h,g)$ using the estimated differences. For a best fit $g_*$, \Cref{lem:compare} bounds $\widehat\Delta(g_*,g)$ by $(1+\alpha)R(g_*)-(1-\alpha)R(g)+\alpha e$. Since $R(g)\ge R(g_*)$, this gives $\widehat\Delta(h,g_*)\le\alpha(2R(g_*)+e)$ for the selected $h$. Adding the estimation error gives
\begin{equation}\label{eq:select}
R(h)\le\frac{(1+3\alpha)R(g_*)+2\alpha e}{1-\alpha}.
\end{equation}

\subsection{Fitting on a Subspace}\label{sec:fit}
For $\dim L\le2r$, let $\F_L$ restrict first-layer weights to $L$. On a grid in $\F_L$, $\mathsf{Fit}(L)$ runs $\mathsf{Select}$ with $\alpha=\eta/(400+\eta)$.
\begin{lemma}\label{lem:fit}
At polynomial cost and tolerance $ce\ell$, $\mathsf{Fit}(L)$ returns $h\in\F_L$ satisfying
\[ R(h)\le(1+\eta/100)\inf_{g\in\F_L}R(g)+\eta e/100. \]
\end{lemma}
\begin{proofsketch}
On a large ball, an extreme preactivation at zero fixes the unit's sign. Clipping it preserves the change in output from zero input. We adjust biases layer by layer to preserve these changes and the output at zero. Rounding then gives $L^2$ error $c\eta e$ for risks at most two. Zero has risk at most one, so \Cref{eq:select} suffices. \Cref{app:net} gives the full proof of \Cref{lem:fit}.
\end{proofsketch}

For $d\le2r$ we are done. Otherwise express a near optimum in an orthonormal basis of its first-layer span, extended to $r$ columns. The same grid in $r$ dimensions contains a $\psi$ such that for some unknown orthonormal frame $V\in\R^{d\times r}$,
\[
 f(x)=\psi(V^\top x),\qquad R(f)\le\Opt+\eta e/100.
\]

\subsection{A Risk Gap Implies a Correlation}\label{sec:gap}
Fix this $\psi,V$. A node is unsuccessful if $R(h)>(1+\eta/2)\Opt+e/2$. Only the analysis tests this. Draw $G'$ with the law of $G$, independently of $(X,Y)$. Set $U=Y-h(Z)$ and $F_*=f(Z+G)-f(Z+G')$.
\begin{lemma}\label{lem:gap}
At an unsuccessful node,
\[\E[UF_*]\ge\eta R(h)/8,\qquad\|F_*\|_2\le4\sqrt{R(h)}.\]
\end{lemma}
\begin{proof}
For fixed $G'$, replacing $G$ changes each first-layer row and bias to $(P_Lw,b+w^\top G')$. This gives a network in $\F_L$. Averaging preserves the prediction law given $Z$, so the squares cancel and $\E[h(Z)F_*]=0$. Thus by \Cref{lem:fit},
\[\begin{aligned}
2\E[UF_*]&=\E[(Y-f(Z+G'))^2]-R(f)\\
&\ge\frac{R(h)}{1+\eta/100}-\frac{\eta e}{100}-R(f).
\end{aligned}\]
Insert $R(f)\le\Opt+\eta e/100$ and $\Opt<(R(h)-e/2)/(1+\eta/2)$ to obtain the first bound. Both predictions have the same distance to $h$, so $\|F_*\|_2\le2\|f-h\|_2\le 2(\sqrt{R(f)}+\sqrt{R(h)})$. Since $R(f)\le R(h)$, this proves the second bound.
\end{proof}

\section{From Residuals to a Short List of Directions}\label{sec:dir}
We can query functions of $U$ but cannot compute $F_*$. We use \Cref{lem:gap} to find a direction that helps correct several columns at once.

\subsection{Measuring Error in the Missing Subspace}

At each node $L=L_0+\ran\widehat V$ with $\dim L_0\le r$. Fixing a column means leaving its estimate unchanged once the error bound is at most $\zeta=\eta e/(1000\sqrt r)$. Subscripts $\mathrm a,\mathrm f$ denote active and fixed columns. On the active columns write $A=R_0^\top R_0$ by Cholesky factorization. We seek a branch with fixed errors at most $\zeta$ and
\[
 E=V_{\rm a}-\widehat V_{\rm a},\qquad \|Eu\|\le\|R_0u\|\quad\forall u .
\]
Thus $A$ bounds the squared error of every linear combination. Rescaling by $R_0^{-1}$ gives $\widetilde E=ER_0^{-1}$ with $\|\widetilde E\|_{\op}\le1$. Since $\widehat V$ lies in $L$, the missing subspace is
\[ S=\ran(P_{L^\perp}V_{\rm a})=\ran(P_{L^\perp}\widetilde E). \]
In $F_*$, replace the fixed columns by their estimates in $L$. Only the remaining columns now depend on $G$ or $G'$. Write the resulting prediction change as $F=F(Z,G,G')$, where
\[
\begin{aligned}
 F={}&\psi(V_{\rm a}^\top(Z+G),\widehat V_{\rm f}^\top Z)\\ 
 &-\psi(V_{\rm a}^\top(Z+G'),\widehat V_{\rm f}^\top Z).
\end{aligned}
\]
Replacing the fixed columns costs at most $\sqrt r\,\zeta$ per evaluation in $L^2$ by the Lipschitz bound. Thus \Cref{lem:gap} and Cauchy--Schwarz give at unsuccessful nodes
\begin{equation}\label{eq:signal}
\E[UF]\ge\eta R(h)/10,\qquad \|F\|_2\le5\sqrt{R(h)}.
\end{equation}
Indeed $\|F-F_*\|_2\le2\sqrt r\,\zeta$ and $e\le2R(h)$. If no columns remain, $F=0$ contradicts \Cref{eq:signal}. Otherwise $L\supseteq L_0$, so a correct initial bound $b_0\le1$ also bounds $\|P_{L^\perp}V\|_{\op}$.
\subsection{Extracting Directions from a Matrix}\label{sec:spectral}
We cannot project onto $S$. Instead, we rank directions using a positive semidefinite matrix $\cM$ on $L^\perp$ built from observable moments. Its trace limits the list size, and its trace on $S$ ensures that one direction is useful.
\begin{lemma}\label{lem:trace}
If $\dim S\le r$ and a positive semidefinite $\cM$ satisfies
\begin{equation}\label{eq:traces}
\tr\cM\le C,\qquad \tr(P_S\cM)\ge c>0,
\end{equation}
some unit eigenvector $v$ among the leading $\lceil2rC/c\rceil$ (or all if fewer) satisfies $\|P_Sv\|^2\ge c/(2C)$.
\end{lemma}
\begin{proof}
Choose an orthonormal eigenbasis with pairs $(\lambda_i,e_i)$ in decreasing eigenvalue order. After $m$ terms the remaining eigenvalues are at most $C/(m+1)$. Since $\sum_i\|P_Se_i\|^2=\dim S$, the omitted contribution is at most $rC/(m+1)$. Taking $m$ to be the list size gives
\[c/2\le\sum_{i\le m}\lambda_i\|P_Se_i\|^2\le C\max_{i\le m}\|P_Se_i\|^2.\qedhere\]
\end{proof}
After fixing columns, consider an unsuccessful node with \Cref{eq:signal}, $\|\widetilde E\|_{\op}\le1$ and $\|P_{L^\perp}V\|_{\op}\le b_0\le1$. The next condition lets $R_0$ predict the scale of each missing component to within a factor of two.
\begin{lemma}\label{lem:dir}
If $\|P_{L^\perp}\widetilde Eu\|\ge\|u\|/2$ for all $u$, a polynomial-cost SQ procedure lists at most $C$ unit vectors in $L^\perp$, one with $\|P_Sv\|\ge c$. Its inverse tolerance is at most
\begin{equation}\label{eq:cost}
 C\ell^{b_1}(1+b_0^2\ell/e)(1+d+\ell)^{b_2}
\end{equation}
for fixed $b_1,b_2$ independent of $b_0$.
\end{lemma}
\begin{proofsketch}
Grouping by $Z$ and $U$ turns the correlation into a moment difference. Two passes give \Cref{eq:traces}, so \Cref{lem:trace} applies. \Cref{app:direction,app:mom} give the full proof of \Cref{lem:dir}.
\end{proofsketch}

\subsection{Weighting Groups by Squared Error}
To build $\cM$, we need to identify the groups that carry the correlation in \Cref{eq:signal}. Partition $Z$ into cells. Within each cell, group the residuals $U$ by sign and by magnitude on a geometric grid of ratio $1+c_1$ for small $c_1>0$.

Let $p_D=\Pr(D)$ for each group $D$. Write $a_D$ for the lower endpoint in magnitude with the sign of $U$. Since $|U-a_D|\le c_1|U|$, rounding changes the correlation by at most $c_1\sqrt{R(h)}\|F\|_2$. After the exclusions below, we have
\begin{equation}\label{eq:weighted}
\begin{aligned}
\sum_D a_Dp_D\E[F\mid D]&\ge cR(h),\\
\mathcal W=\sum_D a_D^2p_D&\asymp R(h).
\end{aligned}
\end{equation}
The second line follows from the first by Cauchy--Schwarz and $\|F\|_2^2\le25R(h)$, since rounding down also gives $\mathcal W\le R(h)$. To compare groups at different scales, divide each prediction change by its signed residual representative. Rewriting \Cref{eq:weighted} now gives
\[ \sum_D\omega_D\,\E[F/a_D\mid D]\ge c,\qquad \omega_D=\frac{p_Da_D^2}{\mathcal W}. \]

A large residual can thus offset a small group probability. This is why the weights reflect squared error.

\textbf{Negligible groups.} A second moment bound on $Y$ does not prevent a tiny set from carrying most of $R(h)$. But such a set matters only if it also contributes to $\E[UF]$. Where $|F|\le\kappa|U|$, the absolute contribution is at most $\kappa R(h)$ for any small $\kappa>0$. Elsewhere, large $|U|$ requires large $|F|$, and
\[ |F|\le\|V_{\rm a}^\top(G-G')\| \]
has a Gaussian tail at scale $b_0$. We can thus cut off $|U|$ at $H_U=\max(2c_1\sqrt e,Cb_0\sqrt\ell)$. At the other end, residuals smaller than $c_1\sqrt e$ cost at most $c_1\sqrt e\,\|F\|_2$ in correlation.

There are at most $N_0=C\ell^{b_1}$ groups. Set $p_{\min}=\min(1/8,ce/(N_0H_U^2))$. Estimate each mass to $p_{\min}/4$ and use estimates at least $3p_{\min}/2$. Every included mass exceeds $p_{\min}$ and omitted groups cost at most $2N_0p_{\min}H_U^2\le2ce$ in squared error. If none qualify, use only the basis of $L$. Dividing by a group mass costs up to $1/p_{\min}$ in precision, explaining the factor $1+b_0^2\ell/e$ in \Cref{eq:cost}.

\textbf{One partition for all residual scales.} Clip $F/a_D$ at magnitude $A_0$. This changes the weighted mean by at most $\|F\|_2^2/(A_0\mathcal W)$, small for large constant $A_0$. With fresh Gaussian $G,G'$ at fixed $Z$, swapping them negates $F$, so the clipped mean is zero. We must detect how conditioning on $D$ changes the law of $G$.

A constant number of threshold tests per bin approximates the clipped mean to constant accuracy. For fixed activation patterns (which units are active in each evaluation), $F\ge t$ reduces to linear inequalities in $Z,G,G'$. We need cells of $Z$ on which these tests barely change. A small absolute threshold error need not suffice if the Gaussian term has tiny variance.

In one inequality let $u,u'$ be the coefficients of the two active input blocks of $\psi$. The random term is $(V_{\rm a}u)^\top G+(V_{\rm a}u')^\top G'$. Under the hypothesis of \Cref{lem:dir}, its standard deviation lies between $\sigma_0/2$ and $\sigma_0$, where

\[\sigma_0^2=\|R_0u\|^2+\|R_0u'\|^2.\]

Replacing $V_{\rm a}$ by $\widehat V_{\rm a}$ in the slope on $Z$ incurs error $E(u+u')$ of norm at most $\sqrt2\sigma_0$. A small constant cell diameter therefore limits its variation to a small fraction of $\sigma_0$. On $\|Z\|_\infty\le C\sqrt\ell$, cut the known affine term at spacing $c\sigma_0$ within $C'\sqrt\ell\,\sigma_0$ of zero. Beyond this range the term dominates the slope error and the Gaussian noise with high probability. At $\sigma_0=0$ both coefficients vanish, so split by the exact sign.

Use the same cuts across all thresholds, patterns and bins. There are polynomially many cells in $\ell$ since $\dim L\le2r$. The bound on $|F|$ controls the tail outside the cube.

Now reweight a group using only $(X,Y)$, so $G'$ stays independent. If its clipped mean differs from zero by a constant, some $H_j(v^\top G)$ with unit $v\in S$ and $1\le j\le k$ has reweighted mean of constant magnitude for a fixed $k$. Otherwise, smoothing the test boundaries and matching these moments would give nearly Gaussian test probabilities and hence a nearly zero clipped mean. \Cref{app:direction} proves this moment comparison.

\subsection{Keeping the Trace Bounded}
A rare group can have large moments in irrelevant directions. We divide its probability mass into parts so each contributes bounded trace per unit mass.

Within $D$, part $i$ is a fractional weight $w_i(X,Y)\in[0,1]$ of mass $m_i=\E[w_i\mid D]>0$. Its mean of a feature $\Psi$ is $\E[w_i\Psi\mid D]/m_i$. For $\Psi=H_\nu(G)$ with $|\nu|=j$, use these means as the Hermite coefficients of $p_j$. Put $p=\sum_{j=1}^k p_j$. Under the original Gaussian law $\gamma$ of $G$, define
\[ M[p]=\sum_{j=1}^k j^{-1}\E_\gamma[\nabla p_j\nabla p_j^\top]. \]
Hermite differentiation cancels the factor $1/j$, so $\tr M[p]=\E_\gamma p^2$. For unit $v\in L^\perp$, integrating the directional derivative against $H_{j-1}(v^\top G)$ and applying Cauchy--Schwarz gives

\[\begin{aligned} &|\langle p_j,H_j(v^\top G)\rangle_\gamma|^2\\ &\qquad\le j^{-1}\E_\gamma[(v^\top\nabla p_j)^2]\le v^\top M[p]v.\end{aligned}\]

The left side is the squared mean of $H_j(v^\top G)$ on the part, since this polynomial lies entirely in degree $j$. Thus the matrix detects a moment in an unknown direction while its trace is just the squared coefficient norm.

\textbf{Finding a part using SQs.} Each group starts with available weight $a=1$. For features $\Psi$, a mass threshold $q_0$ and a norm bound $B_{\rm mom}$, seek $0\le w_i\le a$ with
\[m_i\ge q_0,\qquad\|\E[w_i\Psi\mid D]\|\le m_i B_{\rm mom}.\]
Both constraints depend on $\E[w_i(1,\Psi)\mid D]$. We average choices that reduce the joint violation. Each linear minimization sets $w_i=a$ where its coefficient is negative and zero elsewhere.

After truncation, SQs either rule out feasibility or give mass $\ge q_0/2$ and norm $\le3(B_{\rm mom}+1)$. Subtract $w_i$ from $a$ after each success. The tolerance $cp_{\min}/(1+d+\log(2/p_{\min}))^{b_2}$ proved in \Cref{app:weights} gives \Cref{eq:cost}.

\textbf{First pass.} Set $q_0=q$ for a small constant $q$ and use Hermite features of degrees $1$ through $k$. Starting from zero, add $m_i M[p]$ to the group matrix until failure. Let $\mathcal C$ be the cell containing $D$ and $P$ a pair of activation patterns. Consider a remaining intersection satisfying

\[\E[\1_D\1_P a]\ge q\max\{p_D,\Pr(\mathcal C\cap P)\}.\]

On $\mathcal C\cap P$, a convex restriction of a Gaussian, $\mu=\E[G\mid\mathcal C,P]$ lies in $S$. Centered projections have bounded moments by log-concavity \citep{prekopa}. Outside $S$ the Gaussian coordinates remain independent. If $\|\mu\|\le16/q$, the weight $a\1_P$ within $D$ would be feasible for large constant $B_{\rm mom}$. The first mass bound gives mass at least $q$ and the second bounds the density on the region by $1/q$ relative to its conditional Gaussian law. Cauchy--Schwarz then controls all moments together, since only the bounded-dimensional projection onto $S$ has changed under the region restriction. Averaging the weight over $G'$ given $X,Y$ preserves every measured moment. Thus failure implies $\|\mu\|>16/q$.

\textbf{Second pass.} On the weight left over, use $\Psi=(GG^\top-\Id)/(1+s)^2$ for $s=1,2,4,\ldots$ through the first scale at least $(qp_{\min})^{-1/2}$. At each scale extract until failure with $q_0=q/2$ and a constant Frobenius norm bound. For each part with feature mean $B_i$, add $m_iB_i^2$ to the same matrix. Since $\tr(B_i^2)=\|B_i\|_{\rm F}^2$ and total mass is at most one, the trace stays bounded.

Take the first scale $s\ge\|\mu\|$, reached since $\|\mu\|\le1/\sqrt{\Pr(P\mid\mathcal C)}\le(qp_{\min})^{-1/2}$. If half the intersection remained after this scale, dividing by $(1+s)^2$ would make it feasible. Thus at least half was extracted. Along $v=\mu/\|\mu\|$ the variance on the region is at most one. By Chebyshev's inequality, the fraction with $|v^\top G|<\|\mu\|/2$ is at most $4/\|\mu\|^2<q/4$.

The intersection had at least a $q$ fraction of both the region and $D$. Thus at least a quarter of it, or $q/4$ of $D$, was extracted at large projection. Among at most $4/q$ parts, one has normalized mass at least $q^2/16$ there. Its scale is at most $2\|\mu\|$, so $v^\top B_iv\ge(q^2\|\mu\|^2/64-1)/(1+2\|\mu\|)^2\ge q^2/1152$. Since $v\in S$ and $m_i\ge q/4$, $m_i B_i^2$ contributes a constant to the trace on $S$.

\textbf{Bounding the discarded correlation.} An intersection small relative to $D$ costs little squared residual because each group meets only constantly many patterns. For intersections small relative to $\mathcal C\cap P$, adding a separate error per residual bin would lose a factor growing with $\ell$. Here the common partition is essential.

On $\mathcal C\cap P$, the affine change $F$ has fourth moment at most a constant times its second moment squared. Thus we can restrict $|F|$ to within constant factors of its root mean square there. The fourth moment bounds the upper tail and the lower tail contributes little to the second moment. We can also restrict $|a_D|$ to within constant factors of $|F|$, since otherwise $|a_D F|$ is small compared with $a_D^2+F^2$.

Only constantly many geometric bins remain per region. On a fraction $q$ of a region, Cauchy--Schwarz bounds the share of the second moment by $O(\sqrt q)$. Summing and applying Cauchy--Schwarz again bounds the loss on these bins by $O(q^{1/4}R(h))$, independently of $\ell$.

Groups of total weight $x$ contribute at most $\sqrt{x\mathcal W}\|F\|_2$ to the rounded correlation. Thus either the second pass detects a large mean on groups of constant total weight, or the first captures a constant share of the correlation. Since clipping bounds each term by $A_0$, the latter requires large moments on parts of constant total weight. Both cases give \Cref{eq:traces} for the average with weights $\omega_D$. These weights sum to one, so averaging does not amplify matrix estimation errors.

\section{Proper Learning by Direction Search}\label{sec:tree}
We cannot test the hypothesis of \Cref{lem:dir} without $V$, so we try both updates. Analyze the tree for the $\psi,V$ in \Cref{sec:fit} and a start with $\|P_{L_0^\perp}V\|_{\op}\le b_0$.

\subsection{A Search of Logarithmic Depth}
Initially $\widehat V=0$ and $A=\Id_r$. If a column $u_0$ of $R_0^{-1}$ has norm at least $1/\zeta$, then $\|Eu_0\|\le1$ gives error at most $\zeta$ along $u_0/\|u_0\|$. Rotate the active columns of $V,\widehat V$ to make this a column, changing the inputs of $\psi$ accordingly so $f$ is unchanged. Fix it, restrict $A$ to the remaining basis and repeat.

Call a node valid if fixed columns have error at most $\zeta$ and $E^\top E\preceq A$. The root is valid by orthonormality of $V$, and fixing columns preserves validity.
\begin{lemma}\label{lem:update}
After fixing columns, a valid unsuccessful node below the depth limit has a valid child with $\det A'\le(1-\kappa_{\rm det})\det A$ for a constant $\kappa_{\rm det}>0$.
\end{lemma}
\begin{proofsketch}

\textbf{Tightening.} With $m$ active columns the normalized errors $\widetilde Eu$ have coefficients $u\in\R^m$. Suppose $\|\widetilde Eu\|^2\le1/2$ for some unit $u$. For each point $\hat u$ of a fixed $\delta$-net of the unit sphere in $\R^m$, keep the estimates and set
\[
 A'=R_0^\top[(1+2\delta)\Id-\hat u\hat u^\top/2]R_0.
\]
Choose $u$ to be a minimum eigenvector of $\widetilde E^\top\widetilde E$. Then $\widetilde E^\top\widetilde E\preceq\Id-uu^\top/2$, and the allowance $2\delta$ covers the projection error for $\|\hat u-u\|\le\delta$.

\textbf{Correction.} Otherwise $\|\widetilde Eu\|^2>1/2$ for all unit $u$. If $\|P_L\widetilde E\|_{\op}\ge1/4$, some orthonormal basis vector $v$ of $L$ has $\|\widetilde E^\top v\|\ge1/(4\sqrt{2r})$ since $\dim L\le2r$. Otherwise,
\[
 \|P_{L^\perp}\widetilde Eu\|^2>1/2-1/16>1/4.
\]
Thus \Cref{lem:dir} applies. Its useful vector satisfies $\|\widetilde E^\top v\|\ge\|P_Sv\|/2\ge c/2$ by the same lower bound on singular values. In either case the list contains a direction with a substantial error projection $g_v=\widetilde E^\top v$.

Let $\lambda>0$ be the smaller of the two lower bounds on $\|g_v\|$. Since $\|\widetilde E\|_{\op}\le1$, the unknown $g_v$ lies in the unit ball of $\R^m$. We try a $\delta$-net of this ball with $\delta<\lambda/2$. Subtracting $v\hat g_v^\top$ from $\widetilde E$ changes its error Gram matrix by
\[
 -g_vg_v^\top+(g_v-\hat g_v)(g_v-\hat g_v)^\top.
\]
An exact projection would remove $g_vg_v^\top$. Rounding $g_v$ costs at most $\delta^2$ in the second term and $2\delta$ in operator norm when we replace $g_vg_v^\top$ by $\hat g_v\hat g_v^\top$, since both vectors have norm at most one. Allowing $3\delta$ for these errors gives
\[
\begin{aligned}
 \widehat V_{\rm a}'&=\widehat V_{\rm a}+v\hat g_v^\top R_0,\\
 A'&=R_0^\top[(1+3\delta)\Id-\hat g_v\hat g_v^\top]R_0 .
\end{aligned}
\]
Skip estimates with $\|\hat g_v\|<\lambda/2$. Since $\delta<\lambda/2$, a grid point near the useful $g_v$ passes. Both updates contract one normalized squared axis length by a constant factor and increase the others by at most $3\delta$. Thus small fixed $\delta$ suffices. \Cref{app:updates} gives the full proof of \Cref{lem:update}.
\end{proofsketch}

\textbf{Bounding the depth.} The ellipsoid $R_0^\top\{u:\|u\|\le1\}$ has volume proportional to $\sqrt{\det A}$. Before each update, $\|R_0^{-1}\|_{\rm F}^2\le r/\zeta^2$ gives $\lambda_{\min}(A)\ge\zeta^2/r$. Both update matrices in brackets dominate $\min(1/2,3\delta)\Id$. Thus even just after an update every eigenvalue is at least $c\zeta^2/r$. Fixing a column increases the determinant by at most a factor $O(r/\zeta^2)$ and occurs at most $r$ times. Hence \Cref{lem:update} allows only $O(\ell)$ updates.

If all columns were fixed at an unsuccessful node, $F=0$ would contradict \Cref{eq:signal}. Hence one saved fit has risk at most $(1+\eta/2)\Opt+e/2$. Applying \Cref{eq:select} with $\alpha=\eta/(8+5\eta)$ gives \Cref{eq:goal} after rescaling.

\subsection{Attaining the Precision Bound}

A smaller $b_0$ lowers the residual cutoff, so we can ignore rarer groups. In low dimension we can afford a finer grid of initial subspaces.

If $d\log(2+\ell)>\ell$, take $L_0=\{0\}$ and $b_0=1$ since $\ell=O(d^2)$. Otherwise take $b_0=\ell^{-a}$ with $2a>b_1+b_2+2$. Try spans of $r$ vectors on a grid of mesh $b_0/\sqrt{rd}$ in $[-1,1]^d$. Rounding the true columns gives one span accurate to $b_0$ for all descendants. The grid costs $\exp(O(\ell))$ and \Cref{eq:cost} is $O(1/(e\ell))$, completing \Cref{thm:network}.

\subsection{Query Precision in Fixed and Growing Dimensions}\label{sec:lower}
We return to the original units. Fix $d,\A,\eta$ and $W,\bar B>0$.

\begin{theorem}\label{thm:precision}
If an input-to-output path passes through a ReLU, the optimal worst-case $\Lambda$ is $\Theta(1/(\eps\log(1/\eps)))$ as $\eps\to0$, even for $\Opt=\eps$.
\end{theorem}
\begin{proofsketch}
\Cref{thm:network} gives the upper bound. One path realizes scaled ReLUs on opposite tails. Add independent centered noise of variance $\eps$, so $\Opt=\eps$. Squared norms just above $2(1+\eta)\eps$ and disjoint supports preclude a common predictor satisfying \Cref{eq:goal}. Yet bounded queries distinguish the laws only on those tails.

A Gaussian typically exceeds a high threshold $t$ by order $1/t$. Thus the tail mass is of order $\eps t^2$, with $t^2\asymp\log(1/\eps)$. \Cref{app:tails} gives the full proof of \Cref{thm:precision}.
\end{proofsketch}

For large $d$, different directions can give similar SQ replies but require different predictions. For small $\eps$ and $Q$ polynomial in $d,1/\eps$, a network with two hidden ReLUs can force $\Lambda\ge c\sqrt d/(\eps\log^2(d/\eps))$ even with $W=1$, $0\le Y\le1$ and $\Opt=\eps$. \Cref{app:ramp} proves this dimension-dependent bound.

\subsection{A Proper SQ PTAS for General Halfspaces}\label{sec:half}

For $X\sim\gamma_d$ and arbitrary $Y\in\{-1,1\}$, let $\Opt_{\rm cls}$ be the least error over constants and $\sgn(v^\top X-t)$ with $\|v\|=1$, $t\in\R$ and $\sgn(0)=1$.

\begin{theorem}\label{thm:half}For $0<\eta,\eps\le1$, a proper SQ learner achieves error at most $(1+\eta)\Opt_{\rm cls}+\eps$ with $\max\{Q,\Lambda,\ar\}\le(C(d+1)/\eta)^{C/\eta^2}(1+1/\eps)^C$.\end{theorem}

\begin{proofsketch}Try both constants and label orientations. For a nonconstant optimum $f$ take $t\ge0$. On a unit axis $\theta$ put $Z=\theta^\top X$, $\beta=\|P_{\theta^\perp}v\|$ and $B_\theta=\beta\phi(t)$. The density discounts angular error for distant boundaries. If $\beta=0$, this axis suffices.

For sufficiently small $0<c_0\le1/6$, double $\Gamma$ from $\xi_{\rm cls}=c_0\eta^2\eps$ through the first value at least one. Analyze the first guess at least $\Opt_{\rm cls}$, so $\Gamma\le2(\Opt_{\rm cls}+\xi_{\rm cls})$. Unless a constant suffices, second moments on positive labels give $t\beta=O(1/\sqrt\eta)$ for a candidate axis. Updates using first moments in bands of $Z$ then give $B_\theta=O(\Gamma)$.

For $\beta>0$, set $w=P_{\theta^\perp}v/\beta$. Replacing $w^\top X$ by a fresh Gaussian gives a threshold on $Z$ for each fixed draw. If all such rules have excess error above $\eta\Gamma/8$, averaging gives $\E[Y(f-\E[f\mid Z])]>\eta\Gamma/4$, since error equals $(1-\E[Yf])/2$.

Given $Z$, the threshold along $w$ is $s=(t-(\theta^\top v)Z)/\beta$. The conditional density of $v^\top X$ at $t$ is $\phi(s)/\beta$, so averaging gives $\E\phi(s)=B_\theta$. For $|s|\le C/\sqrt\eta$, smoothing at scale $c\eta$ costs $O(c\eta\phi(s))$ in mean absolute error. Elsewhere we use the majority sign, with error controlled by the bound on $t\beta$. This gives a degree-$O(\eta^{-2})$ polynomial in $w^\top X$ that preserves a constant fraction of the correlation.

Partition $Z$ into short intervals and two tails. Averaging the polynomial coefficients within intervals costs $O(\xi_{\rm cls}^2)$ because resampling $Z$ there rarely changes the sign. Fit $Y$ on the same intervals by polynomials $p$ of this degree in $\theta^\perp$.

Average $M[p]$ from \Cref{sec:dir} by interval probability. Its trace is the squared norm of the fit after removing each interval's constant term. It is $O(\Gamma)$ since $\|Y-f\|_2^2=4\Opt_{\rm cls}$ and the conditionally centered sign has squared norm $O(B_\theta)$. The centered approximating polynomial also has squared norm $O(B_\theta)$. Its correlation with the fit and Cauchy--Schwarz force a quadratic form $\Omega(\eta^2\Gamma^2/B_\theta)$ along $w$. By \Cref{lem:trace}, one of $O(\eta^{-2})$ unit vectors $u\perp\theta$ satisfies $|u^\top w|^2\gtrsim\eta^2\Gamma/B_\theta$.

The best axis in $\mathrm{span}(\theta,u)$ multiplies $\beta$ by $\sqrt{1-|u^\top w|^2}$. A geometric grid of slopes captures a constant fraction of the gain and reduces $B_\theta$ by $\Omega(\eta^2\Gamma)$. Starting at $B_\theta=O(\Gamma)$, we need only $O(\eta^{-2})$ rotations. The grid size grows only logarithmically in $1/\eps$.

Compare thresholds on every visited axis. Rounding costs $\xi_{\rm cls}$ and estimating both errors costs $2\xi_{\rm cls}$. Thus the excess on this branch is at most $\eta\Gamma/8+3\xi_{\rm cls}\le\eta\Opt_{\rm cls}+\eps$. \Cref{app:half} gives the full proof of \Cref{thm:half}.\end{proofsketch}

\section{Conclusion}
A poor fit forces a residual correlation. By weighting groups by squared error and controlling the trace in two passes, we obtain a short list of directions. This yields a proper SQ PTAS for ReLU networks and, with a separate boundary estimate, for general halfspaces.

For networks with two hidden ReLUs, $W=1$ and $0\le Y\le1$, it remains open whether a proper learner using polynomially many queries can achieve $\Lambda=O(\sqrt d/\eps)$ up to logarithmic factors.

\clearpage
\section*{AI Disclosure Statement}
We used OpenAI Codex and ChatGPT to search the literature, develop mathematical derivations, revise proofs, and draft and translate the manuscript. We also used Codex to write pseudocode. AI assistance included expanding intermediate proof steps, checking the assumptions behind the reductions, and tracing approximation errors through the risk bounds. The final statements, derivations, and proofs were independently checked by the authors. The authors take full responsibility for the content of this paper, including all claims, proofs, and references.

\section*{Impact Statement}
This paper presents work whose goal is to advance the field of machine learning. There are many potential societal consequences of our work, none of which we feel must be specifically highlighted here.

\bibliographystyle{preprint}
\bibliography{reference}

@inproceedings{guo2025,
 author={Anxin Guo and Aravindan Vijayaraghavan},
 title={Agnostic Learning of Arbitrary {ReLU} Activation under {Gaussian} Marginals},
 booktitle={Proceedings of the 38th Conference on Learning Theory},
 series={PMLR}, volume={291}, pages={2592--2631},
 year={2025},
 url={https://proceedings.mlr.press/v291/guo25a.html}
}

@inproceedings{relu2020,
 author={Ilias Diakonikolas and Surbhi Goel and Sushrut Karmalkar and Adam R. Klivans and Mahdi Soltanolkotabi},
 title={Approximation Schemes for {ReLU} Regression},
 booktitle={Proceedings of the 33rd Conference on Learning Theory},
 series={PMLR}, volume={125}, pages={1452--1485},
 year={2020},
 url={https://proceedings.mlr.press/v125/diakonikolas20b.html}
}

@inproceedings{proper2021,
 author={Ilias Diakonikolas and Daniel M. Kane and Vasilis Kontonis and Christos Tzamos and Nikos Zarifis},
 title={Agnostic Proper Learning of Halfspaces under {Gaussian} Marginals},
 booktitle={Proceedings of the 34th Conference on Learning Theory},
 series={PMLR}, volume={134}, pages={1522--1551},
 year={2021},
 url={https://proceedings.mlr.press/v134/diakonikolas21b.html}
}

@inproceedings{sq2020,
 pages={13586--13596},
 author={Ilias Diakonikolas and Daniel M. Kane and Nikos Zarifis},
 title={Near-Optimal {SQ} Lower Bounds for Agnostically Learning Halfspaces and {ReLUs} under {Gaussian} Marginals},
 year={2020}, booktitle={Advances in Neural Information Processing Systems}, volume={33},
 url={https://papers.neurips.cc/paper_files/paper/2020/hash/9d7311ba459f9e45ed746755a32dcd11-Abstract.html}
}

@inproceedings{frei2020,
 pages={5417--5428},
 author={Spencer Frei and Yuan Cao and Quanquan Gu},
 title={Agnostic Learning of a Single Neuron with Gradient Descent},
 booktitle={Advances in Neural Information Processing Systems}, volume={33}, year={2020},
 url={https://papers.neurips.cc/paper_files/paper/2020/hash/3a37abdeefe1dab1b30f7c5c7e581b93-Abstract.html}
}

@inproceedings{neuron2022,
 author={Ilias Diakonikolas and Vasilis Kontonis and Christos Tzamos and Nikos Zarifis},
 title={Learning a Single Neuron with Adversarial Label Noise via Gradient Descent},
 booktitle={Proceedings of the 35th Conference on Learning Theory},
 series={PMLR}, volume={178}, pages={4313--4361},
 year={2022},  url={https://proceedings.mlr.press/v178/diakonikolas22c.html}
}

@inproceedings{awasthi2023,
 author={Pranjal Awasthi and Alex Tang and Aravindan Vijayaraghavan},
 title={Agnostic Learning of General {ReLU} Activation Using Gradient Descent},
 booktitle={International Conference on Learning Representations}, year={2023},
 url={https://openreview.net/forum?id=EnrY5TOrbQ}
}

@inproceedings{tikhonov2026,
 author={Sergei Tikhonov and Arsen Vasilyan},
 title={Proper Agnostic Learning of Functions of Halfspaces},
 booktitle={Advances in Neural Information Processing Systems},
 year={2026}, url={https://neurips.cc/virtual/2026/poster/151228}
}

@book{odonnell2014,
 author={Ryan O'Donnell}, title={Analysis of {Boolean} Functions},
 publisher={Cambridge University Press}, year={2014},
 doi={10.1017/CBO9781139814782}
}

@book{golub2013,
 author={Gene H. Golub and {Van Loan}, Charles F.},
 title={Matrix Computations}, edition={fourth},
 publisher={Johns Hopkins University Press}, year={2013},
 doi={10.56021/9781421407944}
}

@inproceedings{optimal2021,
 author={Ilias Diakonikolas and Daniel M. Kane and Thanasis Pittas and Nikos Zarifis},
 title={The Optimality of Polynomial Regression for Agnostic Learning under {Gaussian} Marginals in the {SQ} Model},
 booktitle={Proceedings of the 34th Conference on Learning Theory},
 series={PMLR}, volume={134}, pages={1552--1584},
 year={2021},  url={https://proceedings.mlr.press/v134/diakonikolas21c.html}
}

@inproceedings{goel2019,
  author = {Surbhi Goel and Sushrut Karmalkar and Adam Klivans},
  title = {Time/Accuracy Tradeoffs for Learning a {ReLU} with Respect to {Gaussian} Marginals},
  booktitle = {Advances in Neural Information Processing Systems},
  volume = {32},
  year = {2019},
  url = {https://papers.neurips.cc/paper_files/paper/2019/hash/067a26d87265ea39030f5bd82408ce7c-Abstract.html}
}

@inproceedings{wang2023sharpness,
 author={Puqian Wang and Nikos Zarifis and Ilias Diakonikolas and Jelena Diakonikolas},
 title={Robustly Learning a Single Neuron via Sharpness},
 booktitle={Proceedings of the 40th International Conference on Machine Learning},
 series={PMLR}, volume={202}, pages={36541--36577},
 year={2023},
 url={https://proceedings.mlr.press/v202/wang23aq.html}
}

@inproceedings{functional2020,
 pages={2147--2158},
 author={Surbhi Goel and Aravind Gollakota and Adam Klivans},
 title={Statistical-Query Lower Bounds via Functional Gradients},
 booktitle={Advances in Neural Information Processing Systems},
 volume={33}, year={2020},
 url={https://papers.neurips.cc/paper_files/paper/2020/hash/17257e81a344982579af1ae6415a7b8c-Abstract.html}
}

@inproceedings{halfspace2022,
 author={Ilias Diakonikolas and Vasilis Kontonis and Christos Tzamos and Nikos Zarifis},
 title={Learning General Halfspaces with Adversarial Label Noise via Online Gradient Descent},
 booktitle={Proceedings of the 39th International Conference on Machine Learning},
 series={PMLR}, volume={162}, pages={5118--5141},
 year={2022},
 url={https://proceedings.mlr.press/v162/diakonikolas22b.html}
}

@misc{partition2026,
 author={Ilias Diakonikolas and Giannis Iakovidis and Daniel M. Kane and Mingchen Ma},
 title={{Gaussian} Partitioning for Reliable Learning of Multi-Index Models},
 year={2026}, howpublished={\href{https://arxiv.org/abs/2611.05264}{arXiv:2611.05264}}, eprint={2611.05264}, archivePrefix={arXiv}
}

@article{fukushima1969,
 author={Kunihiko Fukushima}, title={Visual Feature Extraction by a Multilayered Network of Analog Threshold Elements},
 journal={IEEE Transactions on Systems Science and Cybernetics}, volume={5}, number={4}, pages={322--333}, year={1969}, doi={10.1109/TSSC.1969.300225}
}

@inproceedings{nair2010,
 author={Vinod Nair and Geoffrey E. Hinton}, title={Rectified Linear Units Improve Restricted {Boltzmann} Machines},
 booktitle={Proceedings of the 27th International Conference on Machine Learning}, year={2010}, pages={807--814}, url={https://icml.cc/2010/papers/432.pdf}
}

@inproceedings{kss1992,
 author={Michael J. Kearns and Robert E. Schapire and Linda M. Sellie}, title={Toward Efficient Agnostic Learning},
 booktitle={Proceedings of the Fifth Annual ACM Workshop on Computational Learning Theory}, pages={341--352}, year={1992}, doi={10.1145/130385.130424}
}

@article{haussler1992,
 author={David Haussler}, title={Decision Theoretic Generalizations of the {PAC} Model for Neural Net and Other Learning Applications},
 journal={Information and Computation}, volume={100}, number={1}, pages={78--150}, year={1992}, doi={10.1016/0890-5401(92)90010-D}
}

@inproceedings{kearns1993,
 author={Michael Kearns}, title={Efficient Noise-Tolerant Learning from Statistical Queries},
 booktitle={Proceedings of the Twenty-Fifth Annual ACM Symposium on Theory of Computing}, year={1993}, pages={392--401}, doi={10.1145/167088.167200}
}

@inproceedings{feldman2017stat,
 author={Vitaly Feldman}, title={A General Characterization of the Statistical Query Complexity},
 booktitle={Proceedings of the 2017 Conference on Learning Theory}, series={PMLR}, volume={65}, pages={785--830}, year={2017},
 url={https://proceedings.mlr.press/v65/feldman17c.html}
}

@inproceedings{deep, author={Sitan Chen and Adam R. Klivans and Raghu Meka}, title={Learning Deep {ReLU} Networks Is Fixed-Parameter Tractable}, booktitle={2021 {IEEE} 62nd Annual Symposium on Foundations of Computer Science ({FOCS})}, pages={696--707},year={2022},doi={10.1109/FOCS52979.2021.00073}}

@inproceedings{narrow,author={Sitan Chen and Zehao Dou and Surbhi Goel and Adam Klivans and Raghu Meka}, title={Learning Narrow One-Hidden-Layer {ReLU} Networks}, booktitle={Proceedings of the 36th Conference on Learning Theory}, series={PMLR},volume={195}, pages={5580--5614}, year={2023},url={https://proceedings.mlr.press/v195/chen23a.html}}

@misc{positive, author={Zhijie Zheng},title={Polynomial Learning of Positive {ReLU} Networks under {Gaussian} Inputs},howpublished={\href{https://arxiv.org/abs/2610.25116}{arXiv:2610.25116}},year={2026},eprint={2610.25116},archivePrefix={arXiv}}

@inproceedings{mim,author={Ilias Diakonikolas and Giannis Iakovidis and Daniel M. Kane and Lisheng Ren}, title={Algorithms and {SQ} Lower Bounds for Robustly Learning Real-valued Multi-index Models},booktitle={Advances in Neural Information Processing Systems}, volume={38},pages={64933--65003},doi={10.52202/085713-2177},year={2025}}

@inproceedings{leap, author={Alex Damian and Jason D. Lee and Joan Bruna},title={The Generative Leap: {T}ight Sample Complexity for Efficiently Learning {Gaussian} Multi-Index Models},booktitle={Advances in Neural Information Processing Systems}, volume={38},pages={28276--28311},doi={10.52202/085713-0953},year={2025}}

@book{ledoux,author={Michel Ledoux},title={The Concentration of Measure Phenomenon},publisher={American Mathematical Society},series={Mathematical Surveys and Monographs},volume={89},year={2001}}

@book{bpr,author={Saugata Basu and Richard Pollack and Marie-Fran{\c c}oise Roy},title={Algorithms in Real Algebraic Geometry},publisher={Springer},edition={second},year={2006},doi={10.1007/3-540-33099-2}}

@article{prekopa, author={Andr{\'a}s Pr{\'e}kopa},title={On Logarithmic Concave Measures and Functions},journal={Acta Scientiarum Mathematicarum (Szeged)},volume={34},pages={335--343},year={1973}}

\clearpage
\appendix
\onecolumn
\section{Proof of the Network Learning Theorem}\label{app:network}
We prove \Cref{thm:network} by following the operations in \Cref{alg:search}. The grid construction for $\mathsf{Fit}$ proves \Cref{lem:fit} using the risk comparison in \Cref{lem:compare}. The proof of \Cref{lem:gap} in the main text then supplies the residual correlation. We use it to prove \Cref{lem:dir} in two stages, first constructing the groups and then estimating their moments. Finally, \Cref{lem:update} controls a single update. We show how repeating this step gives the search depth and how the choice of initial subspace gives the tolerance bound.

\subsection{Fitting on a Subspace}\label{app:net}
\begin{proof}[Proof of \Cref{lem:fit}]
The routine $\mathsf{Fit}$ needs a finite grid and a way to compare its members. We construct the grid in normalized units on a space of dimension at most $2r$. We use the comparison guarantee of \Cref{lem:compare}, whose proof follows in \Cref{app:compare}.

If $R(f)\le2$, the output at zero is bounded even when large individual biases cancel. Since the zero network is feasible and has risk at most one, this range of risks suffices.

The intercept bound uses only the dimension of the first-layer span. Indeed, if $P$ projects onto the span of the rows of the first layer, then $f(X)=f(PX)$ and $\E\|PX\|^2=\tr P\le r$. Therefore
\[
 |f(0)|\le \E|f(X)|+\E\|PX\|
 \le\sqrt{R(f)}+\|Y\|_2+\sqrt r .
\]
This controls only the final output at zero. A bound on a hidden bias cannot follow from the same calculation because two large hidden outputs may cancel. We therefore describe each unit by its input at the origin and its change away from the origin.

For a hidden unit let $a$ be its preactivation at zero and $H$ the preceding layer's output. Its change from zero input is exactly
\[
 (a+w^\top(H(x)-H(0)))_+-a_+ .
\]
The bias that gives the prescribed $a$ is $a-w^\top H(0)$. We can compute it one layer at a time, since all preceding layers have already been set when we reach this unit. The readout bias is determined in the same way by $f(0)$. Thus the parameters we round can be chosen independently, even though the biases recovered from them depend on earlier layers.

Choose $D=C_r\sqrt{\log(2/\delta_{\rm net})}$ so that $4\E[\|X\|^2\ind{\|X\|>D}]\le\delta_{\rm net}^2/4$ in the working coordinates. For $\|x\|\le D$ write $y=w^\top(H(x)-H(0))$. The preactivation bound gives $|y|\le KD$. In the two ranges where we clip $a$, the centered response satisfies
\[
 (a+y)_+-a_+=
 \begin{cases}
 y,&a\ge KD,\\
 0,&a\le-KD .
 \end{cases}
\]
Replacing $a$ by the closer endpoint leaves the response unchanged. Starting with the input layer, the same calculation now applies inductively because the next layer uses only the preceding changes. The readout agrees at zero by construction, so the two predictors agree throughout the ball. Outside the ball their difference is at most $2\|x\|$ by the two Lipschitz bounds. The choice of $D$ makes the resulting $L^2$ error at most $\delta_{\rm net}/2$.

We spend the remaining half of the error budget on rounding. Round each scalar and each weight row to error at most $b$, projecting rounded rows onto their allowed balls. Projection cannot increase the distance to the original feasible row. To compare two centered responses, first change the scalar $a$, then the row, and finally the preceding layer. The scalar occurs twice, so its cost is at most $2b$. The row error multiplies the original centered activation, whose norm is at most $C_\A K\|x\|$. The rounded row has norm at most $W$, so the maximum coordinate error $E_j(x)$ after layer $j$ satisfies
\[
 E_0(x)=0,\qquad E_{j+1}(x)\le 2b+C_\A b K\|x\|+C_\A W E_j(x).
\]
Iterating through the fixed number of layers and using $\E\|X\|^2\le 2r$ gives output error at most $b\,\poly_\A(1+W)$ in $L^2$. Choose $b$ so this is at most $\delta_{\rm net}/2$. There are only a fixed number of parameters in the working coordinates. Their ranges and $1/b$ are polynomial in $2+W$ and $1/\delta_{\rm net}$, so the grid contains at most $((2+W)/\delta_{\rm net})^{C_\A}$ networks.

For a node with subspace $L$, take $\delta_{\rm net}=c\eta e$. The class $\F_L$ contains zero, so a sequence approaching its optimal risk eventually has risk at most two. For each member $f$ of this sequence a grid point $g$ satisfies
\[
 R(g)\le R(f)+2\sqrt{R(f)}\delta_{\rm net}+\delta_{\rm net}^2
 \le R(f)+\eta e/400
\]
for sufficiently small $c$. Taking the infimum gives the same additive error for the best grid point $g_*$. In \Cref{eq:select}, setting $\alpha=\eta/(400+\eta)$ gives multipliers $1+\eta/100$ on $R(g_*)$ and $\eta/200$ on $e$. Since $(1+\eta/100)/400+1/200\le1/100$, the two errors fit within the budget in \Cref{lem:fit}.

To compute the distance for \Cref{lem:compare}, restrict to the joint span of the two predictors. On a cube of radius $C_r\sqrt\ell$, the squared difference times the Gaussian density has Lipschitz constant $O_r((1+\sqrt\ell)^3)$ by the intercept bound. The omitted integral is at most $e/16$ for a sufficiently large radius constant. A regular grid with cell diameter at most $e$ divided by 32 times the volume and the Lipschitz bound gives error at most $e/8$ including evaluation error. Add $e+e/8$ to this estimate.

Indeed, if the integral estimate is $\widehat d$ and the squared distance is $\|h-g\|_2^2$, the shift ensures
\[
 \|h-g\|_2^2+e\le \widehat d+e+e/8
 \le \|h-g\|_2^2+5e/4\le 2(\|h-g\|_2^2+e).
\]
The lower inequality is useful when the predictors almost coincide. It prevents numerical error from making the clipping level too small.

Gaussian densities on the cube can be evaluated by Taylor expansion to inverse polynomial accuracy with polynomial effort, since the argument is $O_r(\ell)$. Logarithms used in grid sizes and inequalities up to constant factors may equivalently be bounded by counting doublings. The number of grid pairs is polynomial, and \Cref{lem:compare} uses one query per pair at tolerance $c e\ell$.
\end{proof}

\subsection{Comparing Networks at a Common Tolerance}\label{app:compare}
The guarantee for $\mathsf{Select}$ follows from \Cref{eq:select} once we can compare two networks at a tolerance independent of their distance. We now justify the two clipping steps used for that comparison.

\begin{proof}[Proof of \Cref{lem:compare}]
Put $\delta_{hg}=h-g$, $\Sigma_{hg}=h+g-2Y$ and let $t_{hg}$ be twice the supplied estimate. Even if the estimate errs in either direction, $\|\delta_{hg}\|_2^2+e\le t_{hg}\le4(\|\delta_{hg}\|_2^2+e)$. Set
\[
a=2\sqrt{t_{hg}+1/\log(2+1/t_{hg})},\qquad p=\Pr(|\delta_{hg}|>a).
\]
Markov's inequality gives $p\le t_{hg}/a^2\le1/4$. For $p>0$ put $z=\Phi^{-1}(1-p)$. As $t_{hg}\to 0$, the cutoff $a$ tends to zero, so to control the tail at a fixed multiple of $a$ we need a lower bound on the product $za$. For small $t_{hg}$, the choice of $a$ gives
\[
 \log(1/p)\ge\log(1/t_{hg})-\log\log(2+1/t_{hg})+\log 4\gtrsim\log(2+1/t_{hg}).
\]
The Gaussian lower tail estimate $p\gtrsim\phi(z)/(1+z)$ gives $\log(1/p)\lesssim z^2$ because $z\ge\Phi^{-1}(3/4)$. Thus $za\ge c$ for small $t_{hg}$, and for larger $t_{hg}$ both factors are bounded below separately. Since $|\delta_{hg}|$ is 2-Lipschitz, Gaussian isoperimetry \citep{ledoux} gives
\[
\Pr(|\delta_{hg}|>a+u)\le\tail(z+u/2)\le p\exp(-zu/2)
\]
for $u\ge0$. To see how large a cutoff is needed, take $K_{\rm tail}\ge2$ and substitute $x=av$. Since $za\ge c$, the probability of $|\delta_{hg}|>av$ decreases exponentially in $v$ for $v\ge K_{\rm tail}$. The boundary term matters here because we are integrating the full squared difference on the tail. Thus
\[
\begin{aligned}
 \E[\delta_{hg}^2\ind{|\delta_{hg}|>K_{\rm tail}a}]
 &= (K_{\rm tail}a)^2\Pr(|\delta_{hg}|>K_{\rm tail}a)+2\int_{K_{\rm tail}a}^\infty x\Pr(|\delta_{hg}|>x)\,dx\\
 &\le pa^2\left(K_{\rm tail}^2 \exp(-cK_{\rm tail})+2\int_{K_{\rm tail}}^\infty v \exp(-cv)\,dv\right)
 \le Ct_{hg}(K_{\rm tail}+1)^2\exp(-cK_{\rm tail}).
\end{aligned}
\]
For fixed $\delta_{\rm clip}>0$, choose $K_{\rm tail}$ large enough that $s_0=K_{\rm tail}a$ gives $\|\delta_{hg}\ind{|\delta_{hg}|>s_0}\|_2\le\delta_{\rm clip}\sqrt{t_{hg}}$. If $p=0$ this holds directly.

Now query $\clip_s(\delta_{hg}\Sigma_{hg})/s$, where $\clip_s$ clips to $[-s,s]$ and $s=s_0^2/\delta_{\rm clip}$. We chose $s_0$ to control the region where the predictors disagree strongly. On its complement even a very large label is multiplied by a bounded difference, so a second moment suffices. More precisely,
\[
\begin{aligned}
 |\E[\delta_{hg}\Sigma_{hg}-\clip_s(\delta_{hg}\Sigma_{hg})]|
 &\le \E[|\delta_{hg}\Sigma_{hg}|\ind{|\delta_{hg}|>s_0}]+\E[|\delta_{hg}\Sigma_{hg}|\ind{|\delta_{hg}|\le s_0,\,|\delta_{hg}\Sigma_{hg}|>s}]\\
 &\le \delta_{\rm clip}\sqrt{t_{hg}}\,\|\Sigma_{hg}\|_2+(s_0^2/s)\E \Sigma_{hg}^2 .
\end{aligned}
\]
For the first term we used Cauchy--Schwarz and the tail bound at $s_0$. For the second, clipping can change the product only if $|\Sigma_{hg}|>s/s_0$. On that event $s_0|\Sigma_{hg}|\le(s_0^2/s)\Sigma_{hg}^2$. This explains why the second term needs only a second moment of the label.
Both $\delta_{hg}$ and $\Sigma_{hg}$ are sums or differences of the two residuals, so their squared norms are at most $2(R(h)+R(g))$. Since $t_{hg}\le4(\|\delta_{hg}\|_2^2+e)$, taking $\delta_{\rm clip}$ small makes this bias at most half the stated error.

The remaining half pays for the oracle error. Multiplying the reply by $s$ amplifies that error by $s$, so a tolerance proportional to $t_{hg}/s$ suffices. The cutoff was chosen so that
\[
 \frac{t_{hg}}{s}=\frac{\delta_{\rm clip}}{4K_{\rm tail}^2}
 \frac{t_{hg}\log(2+1/t_{hg})}{1+t_{hg}\log(2+1/t_{hg})}\gtrsim_{\delta_{\rm clip}} e\ell .
\]
Indeed $t_{hg}\ge e$ and $t_{hg}\log(2+1/t_{hg})$ is increasing. Thus one tolerance $c_\alpha e\ell$ works for every pair.
\end{proof}

\subsection{From Residuals to Conditional Moments}\label{app:direction}
This is the first part of the proof of \Cref{lem:dir}. Starting with \Cref{eq:signal}, we construct observable groups satisfying \Cref{eq:weighted}. We then show how a change in conditional prediction implies a low-degree moment difference on the missing subspace $S$. The last step is to express each difference as a quadratic form, so that all groups can contribute to one matrix.

\textbf{Residual groups and cutoffs.} For each sign of $U$, divide the range of magnitudes from $c_1\sqrt e$ to $H_U=\max(2c_1\sqrt e,Cb_0\sqrt\ell)$ into intervals of ratio $1+c_1$, shortening the last interval if necessary. Call each signed interval a bin. Intersect each bin with the same partition of $Z$ into convex cells. We first analyze any such partition giving at most $N_0=C\ell^{b_1}$ groups and then construct one that also permits moment comparison.

As in \Cref{sec:dir}, each group $D$ has probability $p_D$ and signed endpoint $a_D$ of smaller magnitude. Set $p_{\min}=\min(1/8,ce/(N_0H_U^2))$. The choice of $p_{\min}$ limits the squared error lost when a group is too small for accurate conditional estimates. We account for this loss after bounding the two tails.

Below the lower cutoff, replacing $U$ by zero changes it by at most $c_1\sqrt e$. Inside a bin, $|U-a_D|\le c_1|U|$. Thus Cauchy--Schwarz bounds the combined loss in correlation by $c_1(\sqrt e+\sqrt{R(h)})\|F\|_2$. Above $H_U$, split at $|F|=\kappa H_U$ for small $\kappa>0$. On the part where $|F|\le\kappa H_U$, we have $|UF|\le\kappa U^2$. Applying Cauchy--Schwarz on the other part gives
\[
 \E[|UF|\ind{|U|>H_U}]\le\kappa R(h)+\sqrt{R(h)}\|F\ind{|F|>\kappa H_U}\|_2.
\]
To control the second term, use the Lipschitz bound $|F|\le\|V_{\rm a}^\top(G-G')\|$. Its right side is independent of $Z$. This lets us also discard the event $\|Z\|_\infty>D_Z=C\sqrt\ell$ in orthonormal coordinates of $L$ without a tail assumption on the residual.

The covariance of $V_{\rm a}^\top(G-G')$ is $2V_{\rm a}^\top P_{L^\perp}V_{\rm a}\preceq2b_0^2\Id$. Diagonalizing it shows that the norm is stochastically dominated by $\sqrt2 b_0\|X_r\|$ for $X_r\sim\gamma_r$. For $b_0>0$, Cauchy--Schwarz with the fourth moment of $\|X_r\|$ and its Gaussian tail gives
\[
 \E[F^2\ind{|F|>\kappa H_U}]
 \le C_r b_0^2\exp(-c_r\kappa^2 H_U^2/b_0^2).
\]
Because $H_U\ge C b_0\sqrt\ell$ and $b_0\le1$, increasing $C$ makes this at most $\kappa^2 e/2$. If $b_0=0$, the Gaussian difference vanishes. For the cutoff in $Z$, use the same Gaussian upper bound on $|F|$ before taking expectations. This upper bound is independent of $Z$, even though $F$ itself need not be. Thus
\[
 \E[F^2\ind{\|Z\|_\infty>D_Z}]
 \le 2r b_0^2\Pr(\|Z\|_\infty>D_Z)\le \kappa^2 e/2 .
\]
For either discarded event, Cauchy--Schwarz now bounds its contribution by $\sqrt{R(h)}\,\kappa\sqrt{e/2}\le\kappa R(h)$. No tail estimate on $Y$ is needed.

After partitioning the cube, estimate each event probability to $p_{\min}/4$ and use events with estimates at least $3p_{\min}/2$. Each used mass exceeds $p_{\min}$. The others have total weighted energy at most $2N_0 H_U^2p_{\min}\le 2ce$, so their contribution is at most $\sqrt{2ce}\|F\|_2$.

Taking $c_1,\kappa,c$ sufficiently small leaves at least $\eta R(h)/20$ in \Cref{eq:weighted}. Cauchy--Schwarz gives $\mathcal W\ge(\eta R(h)/20)^2/\|F\|_2^2$, and rounding down gives $\mathcal W\le R(h)$.

\textbf{A common partition for all bins.} Within a group, we want to compare probabilities of the events $F\ge t$ under the observed and Gaussian laws. The partition must be fine enough that we can replace $Z$ by one representative per cell for this comparison. The required accuracy depends on the residual magnitude, so we start by listing the thresholds for all bins.
For each bin use a grid on $[-A_0,A_0]$ of mesh at most $\delta_0$ including the endpoints, scaled by $|a_D|$. Because $A_0,\delta_0$ are fixed positive constants, the union $\cT$ has only $O(\ell)$ levels. For any fixed $\delta_{\rm tv}>0$ we construct convex cells with representatives $z_{\mathcal C}$ such that for each $t\in\cT$ the tests $F(z,G,G')\ge t$ and $F(z_{\mathcal C},G,G')\ge t$ agree simultaneously for all $z\in \mathcal C$ off a set of product Gaussian probability at most $\delta_{\rm tv}$. Both the exceptional set and the test at $z_{\mathcal C}$ are Boolean combinations of a constant number of halfspaces on $S\oplus S$.

Enumerate the activation patterns in both evaluations, treating a zero preactivation as active. For the output comparison test whether the affine expression for $F-t$ on the pattern is nonnegative. With fixed signs all preactivations and outputs are affine. A test has known coefficients $u,u'$ on the two active inputs, combined coefficient $w$ on the fixed inputs and intercept $b$. Its argument is
\[
 (V_{\rm a}u)^\top G+(V_{\rm a}u')^\top G'+
 \widehat b(z)+(E(u+u'))^\top z,\qquad
 \widehat b(z)=b+(\widehat V_{\rm a}(u+u')+\widehat V_{\rm f}w)^\top z .
\]
Choose a mesh size $\delta_{\rm cell}>0$ and a Gaussian cutoff $z_{\max}>0$. The scale $\sigma_0^2=\|R_0u\|^2+\|R_0u'\|^2$ determines how finely to partition the cell. When $\sigma_0=0$, invertibility of $R_0$ gives $u=u'=0$. The test then depends only on the known affine function $\widehat b(z)$. Partition by its negative, zero and positive sets, ignoring empty sets. If it vanishes identically, the non-strict test is true throughout the cell. Otherwise the singular value assumption places the standard deviation of the first two terms in $[\sigma_0/2,\sigma_0]$, while the last slope has norm at most $\sqrt2\sigma_0$. We therefore divide the cube into cells of diameter at most $\delta_{\rm cell}$ and refine them along levels of $\widehat b/\sigma_0$ spaced at most $\delta_{\rm cell}$ apart in $[-D_*,D_*]$. We include the endpoints and take $D_*=2\sqrt{2r}D_Z+z_{\max}$.

On an interior interval the offset changes by at most $(1+\sqrt2)\delta_{\rm cell}\sigma_0$ across a cell. A sign change requires a Gaussian strip of probability $O(\delta_{\rm cell})$. On exterior intervals it requires an absolute standardized Gaussian value at least $z_{\max}$. For one level the number of tests depends only on the architecture. A union bound gives the desired set by first increasing $z_{\max}$ and then decreasing $\delta_{\rm cell}$.

To see why the strip can be chosen uniformly over the cell, fix its representative $z_{\mathcal C}$. On an interior interval the known offset varies by at most $\delta_{\rm cell}\sigma_0$. The other offset varies by at most $\|E(u+u')\|\delta_{\rm cell}$, and
\[
 \|E(u+u')\|\le \|R_0u\|+\|R_0u'\|\le \sqrt2\sigma_0.
\]
A change of sign anywhere in the cell therefore forces the test at the representative to lie within $(1+\sqrt2)\delta_{\rm cell}\sigma_0$ of zero. The Gaussian density is at most $2/(\sqrt{2\pi}\sigma_0)$, which cancels the scale in the width. On an exterior interval the unknown offset is bounded in magnitude by $\sqrt2\sigma_0\|z\|\le2\sqrt r D_Z\sigma_0$. Subtracting this from $D_*\sigma_0$ leaves at least $z_{\max}\sigma_0$. Thus the sign is fixed throughout the cell unless the Gaussian term crosses that margin. Both exceptional sets depend only on the two Gaussian draws, so the later comparison can use them even after conditioning on a residual group.

Use the relatively open faces of the arrangement as separate cells, including faces on cutting hyperplanes. This keeps the zero sets above intact. Cells of zero probability contribute nothing to the averages. The number of cutting hyperplanes is $O((1+D_Z)(1+|\cT|))$. Enumerating their arrangement and sample points in fixed dimension costs a polynomial in this number \citep{bpr}. This gives $N_0$ after multiplication by the number of bins.

The partition reduces each comparison to a fixed number of halfspace tests. We next show why finitely many directional moments suffice to estimate their probabilities.
Let $X_{\rm test}$ have law $\mathsf P$ on the space of the tests. We compare it with the standard Gaussian law on that space.

For fixed dimension $d_{\rm test}$, number of halfspaces $m$ and error $\delta_{\rm tv}>0$, there are computable $k$ and $\lambda_{\rm mom}>0$ such that
\[
 \big|\E_{\mathsf P} H_j(v^\top X_{\rm test})\big|\le\lambda_{\rm mom}
 \quad(1\le j\le k,\ \|v\|=1)
\]
implies that $\mathsf P$ and $\gamma_{d_{\rm test}}$ differ by at most $\delta_{\rm tv}$ on every Boolean combination of $m$ halfspaces. Here is a direct quantitative choice procedure. Add Gaussian noise of standard deviation $\sigma$ so its norm exceeds $\delta_{\rm strip}=c\delta_{\rm tv}/(m+1)$ with probability at most $c\delta_{\rm tv}$. It suffices that the smoothed laws have total variation at most $\delta_{\rm tv}/3$. Indeed compare on the $\delta_{\rm strip}$-enlargement and erosion of the event and undo the smoothing on the Gaussian side. Only the $2\delta_{\rm strip}$-neighborhoods of the hyperplanes contribute, of total mass $O(m\delta_{\rm strip})$ in addition to the two noise tails.

Take $k\ge2,\lambda_{\rm mom}\le1$. Second moments bound the mass of both smoothed laws outside a fixed ball of volume $V_B$ by $\delta_{\rm tv}/12$ each. Fourier inversion bounds the density difference by the integral of the characteristic function difference times $\exp(-\sigma^2\|\omega\|^2/2)/(2\pi)^{d_{\rm test}}$. Cut off frequencies above $\omega_{\max}$ so the tail is at most $\delta_{\rm tv}/(12V_B)$.

Inside this ball we expand the complex exponential in the frequency direction to degree $2n-1$ and take $k=2n$ to control the remainder. Expanding each monomial in the Hermite basis bounds the error in its expectation by a fixed multiple of $\lambda_{\rm mom}$. In particular, the moment of order $2n$ is at most twice its Gaussian value for sufficiently small $\lambda_{\rm mom}$, so the two Taylor remainders sum to at most $3(\omega_{\max}^2/2)^n/n!$. Choosing $n$ large enough and then $\lambda_{\rm mom}$ small enough makes the integral over the frequency ball less than $\delta_{\rm tv}/(12V_B)$, as required for the total variation bound.

\textbf{From directional moments to a matrix.} Apply the comparison above to the projection onto $S$. For fixed $G'$, each test and its exceptional set involve only a bounded number of halfspaces in $P_S G$. We may then integrate over $G'$ because it is independent of the group. It remains to find large directional moments without knowing $S$.

We use the gradient matrix $M[p]$ of \Cref{sec:dir}. Within $D$, choose weights $w_i\ge0$ with $\sum_i w_i\le1$ and positive conditional masses $m_i=\E[w_i\mid D]$. For each weight form the polynomial $p^{(i)}=\sum_{j=1}^k p^{(i)}_j$ whose degree-$j$ part is
\[
p^{(i)}_j(G)=\sum_{|\nu|=j}\frac{\E[w_i H_\nu(G)\mid D]}{m_i}\,H_\nu(G).
\]
The coefficients use the weighted group law, but the basis and inner products use the original Gaussian law $\gamma$ of $G$. This distinction lets us compare different groups. In particular, $\tr M[p^{(i)}]=\sum_j\|p^{(i)}_j\|_{L^2(\gamma)}^2$, and for each unit $v\in L^\perp$ with directional derivative $\partial_v=v^\top\nabla$,
\begin{equation}\label{eq:direction}
 |\langle p^{(i)}_j,H_j(v^\top G)\rangle_\gamma|^2
\le j^{-1}\E_\gamma[(\partial_v p^{(i)}_j)^2]\le v^\top M[p^{(i)}] v .
\end{equation}
To verify both claims, expand $p^{(i)}_j$ in the orthonormal Hermite basis. Differentiating a basis term in coordinate $b$ multiplies it by $\sqrt{\nu_b}$ and reduces that index by one. For fixed $b$ distinct terms remain orthogonal. Summing over $b$ counts each squared coefficient exactly $j$ times, canceling the factor $1/j$.

For a direction $v$, rotate the first coordinate to $v$. In the inner product with the univariate polynomial $H_{j-1}$, all terms involving other coordinates integrate to zero. Hence
\[
 \langle p^{(i)}_j,H_j(v^\top G)\rangle_\gamma
 =j^{-1/2}\langle \partial_v p^{(i)}_j,H_{j-1}(v^\top G)\rangle_\gamma .
\]
Cauchy--Schwarz gives the first inequality in \Cref{eq:direction}. The second follows by summing nonnegative contributions over the degrees. For $v\in S$ we may further bound the quadratic form by $\tr(P_S M[p^{(i)}])$.

We choose the weights so that the coefficient vector of each $p^{(i)}$ has bounded norm. If no further weight can be chosen, some mass may still be unassigned. Consider an activation region within a cell. We need to detect its mean only when the unassigned mass in its intersection with $D$ accounts for a substantial fraction of both the region and $D$. In this case, bounded centered moments on the region force its mean to have a large component in $S$.

To find this component, we repeat the weight selection with the matrix feature $(GG^\top-\Id)/(1+s)^2$ at increasing scales $s$. For each weight found in this second pass, write $m'_j$ for its conditional mass and $B_j$ for its normalized feature mean. Squaring the symmetric matrix $B_j$ gives a positive semidefinite contribution with trace $\|B_j\|_{\rm F}^2$. Thus bounding the Frobenius norms of the means lets us control the trace of $T_D=\sum_j m'_j B_j^2$.

Finally combine the matrices across all events, with the index $D$ on $m_i,M[p^{(i)}]$ implicit,
\begin{equation}\label{eq:matrix}
\cM=\sum_D\omega_D
 \left(T_D+\sum_i m_i M[p^{(i)}]\right).
\end{equation}
The proof of \Cref{lem:dir} now reduces to controlling two traces. The weights must keep $\tr\cM$ bounded while ensuring $\tr(P_S\cM)$ stays above a positive constant. We next construct the weights, prove both bounds and quantify how accurately the SQ learner must estimate the matrix.

\subsection{Two Passes and the Trace Bounds}\label{app:mom}
Fix a residual group $D$ in a cell $\mathcal C$ with $p_D\ge p_{\min}$. If $P$ is a pair of activation patterns with ties resolved consistently, conditioning on $\mathcal C\cap P$ restricts the Gaussian vector $(Z,G,G')$ to a convex polyhedron on which $F$ is affine. The patterns depend on the two Gaussian draws only through $S\oplus S$. Consequently, for $\mu=\E[G\mid \mathcal C,P]$ and $\Pr(P\mid \mathcal C)>0$ we have $\mu\in S$. Moreover, $\|\mu\|\le1/\sqrt{\Pr(P\mid\mathcal C)}$ follows by applying Cauchy--Schwarz in the direction of the mean and using the independence of $G$ and $\mathcal C$.

For any unit vector $v$, completing the square shows that $\log\E[\exp(tv^\top G)\mid \mathcal C,P]-t^2/2$ is concave in $t$, by log-concavity of the Gaussian probability of a translated convex set \citep{prekopa}. Its tangent at zero gives a standard sub-Gaussian bound about $v^\top\mu$, hence variance at most one. Also, by log-concavity of the tails of an affine image,
\[
 \E[F^4\mid \mathcal C,P]\le C_4\sigma_{\mathcal C,P}^4,\qquad \sigma_{\mathcal C,P}^2=\E[F^2\mid \mathcal C,P].
\]
Indeed for $\sigma_{\mathcal C,P}>0$ the upper tail at $-2\sigma_{\mathcal C,P}$ is at least $3/4$, and at $2\sigma_{\mathcal C,P}$ it is at most $1/4$. Extrapolating the secant of its logarithm gives exponential decay in units of $\sigma_{\mathcal C,P}$, also for $-F$. Integrating gives the bound.

Let $\mathbf H_k(G)$ list all Hermite basis functions in $G$ of degrees $1$ through $k$. For a weight $0\le w\le1$ with $\E[w\mid\mathcal C,P]\ge q_0>0$, set $\E_w[g]=\E[wg\mid\mathcal C,P]/\E[w\mid\mathcal C,P]$. Then
\begin{equation}\label{eq:convex}
 \|\E_w\mathbf H_k(G)\|\le C_{r,k}q_0^{-1/2}(1+\|\mu\|)^k,\qquad
 \|\E_w(GG^\top-\Id)\|_{\rm F}\le C_r q_0^{-1/2}(1+\|\mu\|)^2.
\end{equation}
Expand a polynomial $\mathsf p$ of degree at most $k$ as $\sum_\nu H_\nu(P_S G)\mathsf p_\nu(P_{S^\perp}G)$. The second coordinates remain independent standard Gaussian in their space. There are at most $\binom{r+k}k$ terms. The centered moment bounds just proved and orthogonality give
\[
 \E[\mathsf p^2\mid \mathcal C,P]\le C_{r,k}(1+\|\mu\|)^{2k}\sum_\nu\|\mathsf p_\nu\|_2^2
 = C_{r,k}(1+\|\mu\|)^{2k}\|\mathsf p\|_{L^2(\gamma)}^2.
\]
Apply Cauchy--Schwarz to the weight and take the supremum over unit coefficients. The matrix assertion uses $\|G^\top B G-\tr B\|_2=\sqrt2\|B\|_{\rm F}$ for symmetric $B$ under the reference Gaussian.
In detail, $0\le w\le1$ implies $w^2\le w$. Dividing by the mass of the weight after Cauchy--Schwarz therefore costs only its inverse square root,
\[
 |\E_w \mathsf p|^2
 \le\frac{\E[w^2\mid\mathcal C,P]\,\E[\mathsf p^2\mid\mathcal C,P]}
          {\E[w\mid\mathcal C,P]^2}
 \le \frac{\E[\mathsf p^2\mid\mathcal C,P]}{q_0}.
\]
Taking $\mathsf p$ to be a unit linear combination of the features gives the vector bound. Taking it to be the centered quadratic form above and maximizing over $\|B\|_{\rm F}=1$ gives the matrix bound.

\subsubsection{Computing Weights Using Only Observations}\label{app:weights}
Each pass through a residual group $D$ must find a substantial part whose moments are small enough to estimate. The two passes differ only in their features and thresholds. Write $\E_D$ for expectation conditional on $D$, with $p_D\ge p_{\min}>0$. Let $a=a(X,Y)\in[0,1]$ be the observable weight still available. For $0\le w\le a$, the mass is $\E_D w$ and the normalized moment is $\E_D[w\Psi]/\E_D w$ when the mass is positive.

Take $\Psi=\mathbf H_k(G)$ or $\Psi=(GG^\top-\Id)/(1+s)^2$ with $s\ge1$, using the Euclidean or Frobenius norm respectively. Fix $k$, $0<q_0<1$ and $B_{\rm mom}\ge1$. For matrix features, stack the columns into a vector so Euclidean length equals the Frobenius norm.
We seek a weight of mass at least $q_0$ and normalized moment norm at most $B_{\rm mom}$. The algorithm may relax both bounds on success, but failure rules out a solution to the original constraints. Its SQ tolerance is $cp_{\min}/(1+d+\log(2/p_{\min}))^{b_2}$.
\begin{lemma}\label{lem:groupweight}
At polynomial cost, the SQ procedure either rules out the original constraints or returns an observable $0\le w\le a$ with mass at least $q_0/2$ and normalized moment norm at most $3(B_{\rm mom}+1)$.
\end{lemma}
\begin{proof}

Set $\delta_{\rm wt}=q_0/32$. Zero the features outside $\|G\|\le C_k\sqrt{1+d+\log(2/p_{\min})}$, obtaining $\Psi'$ of norm at most $B_{\rm feat}=(C_k(1+d+\log(2/p_{\min})))^{C_k}$. For any weight the unnormalized moment changes by at most $\delta_{\rm wt}$ by increasing the cutoff constant. Indeed $\Pr(\|G\|>x)\le2^{d/2}\exp(-x^2/4)$ and the unconditional second moment of the feature norm is polynomial in $d$ by orthogonality. Use Cauchy--Schwarz before dividing by $p_D$.

Let $b=q_0 B_{\rm mom}+\delta_{\rm wt}$ and $B_{\rm vec}=B_{\rm feat}+b+2$. Consider vectors of norm at most $B_{\rm vec}$ of the form
\[
 \mathbf{t}(w,z)=(\E_D[w\Psi']-z,\E_D w-q_0),\qquad 0\le w\le a,\quad\|z\|\le b .
\]
If a weight meeting the stronger conditions exists, scale it to mass $q_0$ and take $z$ equal to its truncated moment. This gives zero. For a linear objective with coefficients $\mathbf{s}=(\mathbf{s}_1,s_2)$, a minimizer is
\[
 w=a\ind{\mathbf{s}_1^\top \Psi'+s_2<0},\qquad
 z=b \mathbf{s}_1/\|\mathbf{s}_1\|\quad (z=0\text{ if }\mathbf{s}_1=0).
\]

The last coordinate in $\mathbf{t}(w,z)$ enforces the mass constraint. The other coordinates measure how far the unnormalized moment is from the ball of radius $b$. In particular, the learner can minimize the linear objective without enumerating functions $w$. The part that depends on the weight is
\[
 \E_D\!\left[w\big(\mathbf{s}_1^\top \Psi'+s_2\big)\right].
\]
At each observation its minimum is attained at the largest allowed weight if the coefficient is negative and at zero otherwise. Independently, minimizing $-\mathbf{s}_1^\top z$ over the ball gives the stated $z$. Thus the minimization for a given objective is exact. Only the objective at the next round needs to be estimated.
At round $i$ the objective is the estimated average of the preceding vectors, initialized at zero. We estimate each new vector $\mathbf{t}_i$ to Euclidean error $\delta_{\rm wt}^2/(16B_{\rm vec})$. To compare this procedure with exact minimization, write $\overline{\mathbf{t}}_i$ for the true running average and $\mathbf{s}$ for the estimate of $\overline{\mathbf{t}}_{i-1}$. If zero is feasible, minimizing the objective gives $\mathbf{s}^\top \mathbf{t}_i\le0$, and hence
\[
 \overline{\mathbf{t}}_{i-1}^\top \mathbf{t}_i
 \le\|\overline{\mathbf{t}}_{i-1}-\mathbf{s}\|\,\|\mathbf{t}_i\|\le\delta_{\rm wt}^2/16 .
\]
The point of averaging is that this one-sided estimate controls every cross term in the squared norm of the sum. Indeed, since $\sum_{j<i}\mathbf{t}_j=(i-1)\overline{\mathbf{t}}_{i-1}$,
\[
 \Big\|\sum_{i=1}^n \mathbf{t}_i\Big\|^2
 \le nB_{\rm vec}^2+2\sum_{i=2}^n(i-1)\delta_{\rm wt}^2/16 .
\]
Dividing by $n^2$ yields
\[
 \|\overline{\mathbf{t}}_n\|^2\le B_{\rm vec}^2/n+\delta_{\rm wt}^2/16.
\]
After $n=\lceil4B_{\rm vec}^2/\delta_{\rm wt}^2\rceil$ rounds we report failure if the estimated norm exceeds $2\delta_{\rm wt}$. Otherwise the true norm is at most $3\delta_{\rm wt}$, so the average weight has mass at least $q_0-3\delta_{\rm wt}$ and its moment vector before normalization has norm at most $b+4\delta_{\rm wt}$. Because the average weight is the old weight times an average of indicators, we can evaluate the remainder after repeated subtractions by multiplying the corresponding factors.
To verify the stopping rule, observe that feasibility makes the true average norm at most $\sqrt{5}\delta_{\rm wt}/4$. The estimation error of the average is at most $\delta_{\rm wt}^2/(16B_{\rm vec})$, so a feasible instance passes the test. Conversely, if the test passes, the last coordinate controls the mass and the first coordinates control the truncated moment. Restoring the discarded tail costs at most $\delta_{\rm wt}$ more. The normalized moment is consequently bounded by
\[
 \frac{b+4\delta_{\rm wt}}{q_0-3\delta_{\rm wt}}
 =\frac{32B_{\rm mom}+5}{29}\le 3(B_{\rm mom}+1).
\]

To implement conditioning, take any observable coordinate $u(X,Y)$, including its weight, clipped to $[-B_{\rm feat},B_{\rm feat}]$. Two ordinary SQs estimate the numerator and denominator of
\[
 \E[u(X,Y)\mid D]=B_{\rm feat}\frac{\E[\1_D u(X,Y)/B_{\rm feat}]}{\E[\1_D]} .
\]
The numerator in the fraction has magnitude at most $p_D$. Errors of size $\delta_{\rm SQ} p_{\min}$ in both estimates thus give error at most $4B_{\rm feat}\delta_{\rm SQ}$ for $\delta_{\rm SQ}\le1/2$ and $p_D\ge p_{\min}$. This costs only one factor of $1/p_{\min}$ in inverse tolerance, even when the weights are chosen adaptively.

In detail, write $b_D$ for the exact numerator after division by $B_{\rm feat}$ and use hats for estimates. The estimated denominator is at least $p_D/2$. Subtracting the two ratios before taking absolute values gives
\[
 \left|\frac{\widehat b_D}{\widehat p_D}-\frac{b_D}{p_D}\right|
 \le\frac{|\widehat b_D-b_D|}{\widehat p_D}
 +\frac{|b_D|}{p_D}\frac{|\widehat p_D-p_D|}{\widehat p_D}
 \le4\delta_{\rm SQ} .
\]
The cancellation of $p_D$ in the second term is essential for a rare group. A bound using only $|b_D|\le1$ would introduce a spurious second inverse power of its probability.

For a vector, divide the target error by the square root of its dimension. The bounds on the clipped coordinates then allow tolerance $cp_{\min}/(1+d+\log(2/p_{\min}))^{b_2}$ throughout.

The number of rounds and the number of coordinates per round are polynomial in $1+d+\log(2/p_{\min})$ for the fixed parameters. Each returned weight is an average of the computable weights in these rounds.
\end{proof}

We now apply the procedure twice. The first pass collects weights with bounded Hermite moments. Any substantial part of a pattern left over must have a large mean, which we can locate in a second pass using only quadratic features.
Fix $0<q<1/4$ and start with weight one. We apply \Cref{lem:groupweight} to $\mathbf H_k$ with mass threshold $q$, setting $B_{\rm mom}$ to the larger of one and the first bound in \Cref{eq:convex} evaluated at $q_0=q,\|\mu\|=16/q$. After each successful call we subtract the returned weight. When the procedure stops, write $a$ for the remaining weight and suppose that for some activation pattern $P$ the weighted intersection $w_{D,P}=\1_D\1_P a$ satisfies
\begin{equation}\label{eq:double}
 \E w_{D,P}\ge q\max\{p_D,\Pr(\mathcal C\cap P)\}.
\end{equation}
Then $\|\mu\|>16/q$. Otherwise $w_{D,P}$ would give a feasible weight by \Cref{eq:convex}. Even if $w_{D,P}$ uses $G'$, averaging over $G'$ given the observations preserves the mass and every measured moment.

Continue subtracting weights by \Cref{lem:groupweight}, now with features $(GG^\top-\Id)/(1+s)^2$ for $s=1,2,4,\ldots$ through the first scale at least $(qp_{\min})^{-1/2}$. At each scale use mass threshold $q/2$ and $B_{\rm mom}=\max(1,C_r\sqrt{2/q})$, proceeding to the next scale upon failure. Use the matrix $T_D$ from \Cref{app:direction}. There are at most $4/q$ successes across all scales and $\tr T_D$ is bounded since the Frobenius norms are bounded and the masses sum to at most one.

Consider the direction $v=\mu/\|\mu\|$. The algorithm does not know the conditional mean $\mu$. We analyze the first tested scale $s\ge \|\mu\|$, for which $s<2\|\mu\|$. This scale is reached because \Cref{eq:double} gives $\Pr(\mathcal C\cap P)\ge qp_D\ge qp_{\min}$, and hence $\|\mu\|\le1/\sqrt{\Pr(P\mid\mathcal C)}\le(qp_{\min})^{-1/2}$.

There is a potential mismatch between the weight that proves feasibility and the weights the algorithm can compute. Let $a'$ be the remaining observable weight when the procedure stops at this scale, and put $w'=\1_D\1_P a'$. If more than half of the original intersection remains, then
\[
 \E w'>\tfrac12\E w_{D,P}\ge
 \tfrac q2\max\{p_D,\Pr(\mathcal C\cap P)\}.
\]
The second mass bound lets us apply \Cref{eq:convex} inside the convex region. Since $s\ge\|\mu\|$, division by $(1+s)^2$ cancels the entire mean factor. The first mass bound gives the required fraction within $D$. Finally $\E[w'\mid X,Y]\le a'$ is supported on $D$ and has exactly the same integrals against every function of $G$. This produces an admissible weight for the stronger feasibility condition, even though $P$ itself is hidden.

Failure at this scale rules out that possibility. At least half of the original weighted intersection has therefore been assigned to successful calls at this or earlier scales. We next show why one of their matrices must have a large quadratic form along $v$.

It remains to check that the removed mass carries the mean shift. Under $\mathcal C,P$ the scalar $v^\top G$ has mean $\|\mu\|$ and variance at most one. Consequently
\[
 \Pr(|v^\top G|<\|\mu\|/2\mid \mathcal C,P)\le 4/\|\mu\|^2\le q/4 .
\]
By \Cref{eq:double} the exceptional set accounts for at most one quarter of the original mass of $w_{D,P}$. Consequently at least $qp_D/4$ was removed from the region where $|v^\top G|\ge \|\mu\|/2$. Since there were at most $4/q$ successful removals, at least one assigned conditional mass $q^2/16$ or more to this region given $D$. Normalizing by the mass of that removal can only increase the fraction, so its matrix satisfies
\[
 v^\top B_j v\ge\frac{q^2\|\mu\|^2/64-1}{(1+2\|\mu\|)^2}\ge q^2/1152,
 \qquad \tr(P_ST_D)\ge(q/4)(q^2/1152)^2 .
\]
Here we used $m'_j\ge q/4$ and $\|B_jv\|^2\ge(v^\top B_jv)^2$. The constants are independent of $p_{\min}$.

We finish the proof of \Cref{lem:dir}. With the weights $\omega_D$ of \Cref{sec:dir}, let $\B$ be the events for which \Cref{eq:double} holds for some pattern. By Cauchy--Schwarz their remainders contribute at most $5R(h)(\sum_{D\in\B}\omega_D)^{1/2}$ in absolute value to \Cref{eq:weighted}. We first bound all other remainders.

\textbf{An error bound independent of the number of residual bins.} A separate error estimate for every bin would introduce a factor growing with $\ell$. Instead we compare the residual scale in a bin with the root mean square $\sigma_{\mathcal C,P}$ of $F$ on its activation region. When the scales are far apart we can charge the product to one of two squared norms that we already control.

Fix $0<\delta_{\rm ratio}<1$. We keep terms for which both $|F|/\sigma_{\mathcal C,P}$ and $|a_D|/|F|$ lie in $[\delta_{\rm ratio},1/\delta_{\rm ratio}]$. Zero products cost nothing. For the first ratio, the lower tail contributes at most $\delta_{\rm ratio}^2\sigma_{\mathcal C,P}^2$ to the conditional second moment. On the upper tail we have
\[
 F^2\ind{|F|>\sigma_{\mathcal C,P}/\delta_{\rm ratio}}\le \delta_{\rm ratio}^2 F^4/\sigma_{\mathcal C,P}^2 .
\]

By the fourth moment bound, the discarded second moment summed over regions is at most $(1+C_4)\delta_{\rm ratio}^2\|F\|_2^2$. Cauchy--Schwarz bounds the lost correlation by $\sqrt{1+C_4}\,\delta_{\rm ratio}\sqrt{\mathcal W}\|F\|_2$. For the second ratio the two tails satisfy $|a_DF|\le \delta_{\rm ratio} F^2$ and $|a_DF|\le \delta_{\rm ratio} a_D^2$, respectively. Thus the combined loss is $O(\delta_{\rm ratio}R(h))$.

Multiplying the two ratios shows that $\delta_{\rm ratio}^2\sigma_{\mathcal C,P}\le |a_D|\le \delta_{\rm ratio}^{-2}\sigma_{\mathcal C,P}$. Since adjacent magnitudes have ratio $1+c_1$, each region meets at most $2(1+4\log(1/\delta_{\rm ratio})/\log(1+c_1))$ relevant bins, counting both signs. This bound is independent of the total number of bins because all levels use the same partition.

For $D\notin\B$, every pattern fails at least one mass test in \Cref{eq:double}. If $\E w_{D,P}<q p_D$, summing $a_D^2\E w_{D,P}$ over these patterns and groups gives at most $Cq\mathcal W$, since the architecture fixes the number of patterns. Hence their contribution is at most $C\sqrt{q\mathcal W}\|F\|_2$.

Otherwise $\E w_{D,P}<q\Pr(\mathcal C\cap P)$. Since $w_{D,P}^2\le w_{D,P}$ and $w_{D,P}$ vanishes off this region,
\[
 \E[w_{D,P}F^2]\le\sqrt{\E w_{D,P}\cdot\E[\1_{\mathcal C\cap P}F^4]}
 \le\sqrt{C_4q}\,\sigma_{\mathcal C,P}^2\Pr(\mathcal C\cap P).
\]
Summing first over the relevant bins and then over regions bounds the corresponding second moment by $C_{\delta_{\rm ratio}}\sqrt q\,\|F\|_2^2$. A final application of Cauchy--Schwarz with the residuals introduces the fourth root of $q$. In total the discarded correlation is at most
\[
 (C\delta_{\rm ratio}+C\sqrt q+C_{\delta_{\rm ratio}} q^{1/4})R(h).
\]
Choose $\delta_{\rm ratio}$ first and then $q$ to make this at most $\eta R(h)/200$.

\textbf{From the mass of the remainder to a direction.} The preceding estimate leaves two ways to account for the correlation. If the groups in $\B$ have appreciable total weight, their second moments already give the required direction. Otherwise the correlation must come from the weights chosen in the first stage. We now show that a positive fraction of those weights must change at least one low-degree moment.

For the weights from the first stage, let $\EE$ contain pairs $(D,i)$ for which some directional moment on $S$ exceeds $\lambda_{\rm mom}$ in absolute value, using the moment bound in \Cref{app:direction} in dimension at most $2r$. For other pairs the same moment condition holds on $S\oplus S$ because $G'$ is independent and $\E_N H_j(ax+bN)=a^jH_j(x)$ for $a^2+b^2=1$. The latter identity follows from the Hermite generating function.

For each level the exceptional set for the cell thus has probability at most $2\delta_{\rm tv}$ in that component. The fixed test differs from its Gaussian probability by at most $\delta_{\rm tv}$. This argument allows arbitrary dependence of $Z$ and $G$ within a component.

For a pair outside $\EE$, these comparisons control threshold probabilities. To turn them into a mean, fix one signed bin and write $x=F/|a_D|$. Use the grid $-A_0=t_0<\cdots<t_m=A_0$ from \Cref{app:direction} before scaling. Since $x\ge t_j$ is exactly $F\ge |a_D|t_j$, our comparisons apply directly to the indicators in
\[
 q_{\rm grid}(x)=-A_0+\sum_{j=1}^m(t_j-t_{j-1})\ind{x\ge t_j}.
\]
At $x=t_j$ the sum telescopes to $q_{\rm grid}(t_j)=t_j$, including both endpoints. Between successive levels the function gives the lower endpoint, and outside the grid it equals the clipped value. Thus
\[
  0\le\clip_{A_0}(x)-q_{\rm grid}(x)\le\delta_0
  \qquad\text{for every }x\in\R.
\]
This bound holds even if $F$ has an atom at a threshold. Taking expectations replaces each indicator by its probability. The indicator coefficients are nonnegative and sum to $2A_0$, so making the grid finer does not amplify the probability error. Under the reference law at the representative, exchanging $G$ and $G'$ negates $F$. Hence the clipped value has mean zero by oddness. We use this symmetry before rounding, since the step function need not be odd.

The two rounding errors together cost at most $2\delta_0$. For pairs in $\EE$ we simply use the bound $A_0$ on the clipped absolute value. To return to the original units we multiply by $a_D^2p_Dm_i$. The error from undoing the clipping satisfies $|a_D||F-\clip_{A_0|a_D|}(F)|\le F^2/A_0$. Because the component weights sum to at most one within each group and the groups are disjoint, the sum of these errors is at most $\|F\|_2^2/A_0$. For each component let $\E_{D,i}F=\E[w_iF\mid D]/m_i$. Summing gives
\[
 \sum_{D,i}|a_D|p_Dm_i|\E_{D,i}F|
 \le \|F\|_2^2/A_0+(2\delta_0+6A_0\delta_{\rm tv})\mathcal W+
 A_0 \mathcal W\sum_{(D,i)\in\EE}\omega_Dm_i .
\]
For clarity, the coefficient $6A_0\delta_{\rm tv}$ comes from two comparisons at each level. Moving to $z_{\mathcal C}$ can change the indicator only on the exceptional set, at cost $2\delta_{\rm tv}$. Replacing the conditional law at $z_{\mathcal C}$ by the reference Gaussian costs at most $\delta_{\rm tv}$ more. Each indicator is multiplied by the jump size of the step approximation. The jumps sum to $2A_0$, so the bound is independent of the number of levels.

Choose $A_0$ large and then $\delta_0,\delta_{\rm tv}$ small so that the first two terms together are at most $\eta R(h)/100$. These choices determine the partition and the required moment accuracy.

We can now compare the correlation in \Cref{eq:weighted} with the two contributions that remain. Dividing by $R(h)$ and using $\mathcal W\le R(h)$ gives
\[
 \frac{\eta}{20}\le\frac{\eta}{200}+\frac{\eta}{100}
 +5\sqrt{\sum_{D\in\B}\omega_D}+A_0\sum_{(D,i)\in\EE}\omega_Dm_i.
\]
At least one of the last two terms is at least $7\eta/400$. For a group in $\B$ we proved a lower bound on $\tr(P_ST_D)$. For a pair in $\EE$, \Cref{eq:direction} gives $\tr(P_SM[p^{(i)}])\ge\lambda_{\rm mom}^2$. Since all summands in \Cref{eq:matrix} are positive semidefinite,
\[
 \tr(P_S\cM)\ge
 \frac q4\left(\frac{q^2}{1152}\right)^2\sum_{D\in\B}\omega_D+
 \lambda_{\rm mom}^2\sum_{(D,i)\in\EE}\omega_Dm_i\ge c .
\]
The lower bound is independent of $d$ and $e$. Averaging the uniform trace bounds for the same matrices gives $\tr\cM\le C$.

\textbf{Stability under estimation.} The preceding inequalities involve population moments. To use them in an SQ algorithm we must control perturbations without summing an error for every group.

To implement this last step approximate the masses to a fixed relative error and the moments to fixed Euclidean or Frobenius error. For polynomials $p,p'$ the $L^2(\gamma)$ distance equals the Euclidean distance between their Hermite coefficient vectors. Use $M[p]$ as in \Cref{app:direction}. By Cauchy--Schwarz and the trace identity,
\[
 \|M[p]-M[p']\|_{\op}\le(\|p\|_{L^2(\gamma)}+\|p'\|_{L^2(\gamma)})\|p-p'\|_{L^2(\gamma)}.
\]
Indeed, for a unit vector $v$ the quadratic form is the squared norm of the vector of directional derivatives, with the degree-$j$ derivative divided by $\sqrt j$. The trace identity bounds this linear map by one in operator norm. Subtracting two squared norms and taking a supremum over $v$ proves the inequality.

For the second moments, the matrices need not commute. The corresponding bound follows from
\[
 B_j^2-\widehat B_j^2
 =B_j(B_j-\widehat B_j)+(B_j-\widehat B_j)\widehat B_j .
\]
Each term has operator norm at most the product of the two Frobenius norms. The same bound holds for the absolute trace by Cauchy--Schwarz.

Suppose each $p_D$ has relative error at most $\delta_{\rm mass}<1/2$. Because $\mathcal W$ is a positive weighted sum of these probabilities, its relative error is also at most $\delta_{\rm mass}$. Dividing the two estimates thus gives
\[
 \frac{1-\delta_{\rm mass}}{1+\delta_{\rm mass}}\omega_D\le\widehat\omega_D
 \le\frac{1+\delta_{\rm mass}}{1-\delta_{\rm mass}}\omega_D,\qquad
 \sum_D|\widehat\omega_D-\omega_D|\le\frac{2\delta_{\rm mass}}{1-\delta_{\rm mass}}.
\]
Within each group the positive masses in \Cref{lem:groupweight} are at least $q/4$, so there are at most $4/q$ of them and fixed absolute accuracy suffices for fixed relative accuracy. First replace the group matrices by their estimates, keeping the weights fixed. Since the weights sum to one, the resulting error is at most the largest error for one group. Then replace the weights and use the displayed bound times the largest estimated matrix norm. The same two steps apply to traces. Thus we can make the operator error at most $c/(8r)$ while at most doubling the trace bound.

Approximate orthogonal diagonalization to the same order suffices. Jacobi rotations eliminating the largest off-diagonal entry reduce the squared off-diagonal sum by a fraction at least $2/(d(d-1))$ per step for $d>1$ \citep{golub2013}. The two perturbations together decrease the projected trace by at most $r\cdot 2c/(8r)=c/4$, since $\dim S\le r$. Thus \Cref{lem:trace} applies to the diagonal approximation with $3c/4$ in place of $c$ and twice the original trace bound. The learner adds the corresponding basis vectors in $L^\perp$ to $\mathcal D$. If no group passes the mass test, it uses only the basis of $L$. It never computes $P_S$.

Finally $p_{\min}^{-1}\le C\ell^{b_1}(1+b_0^2\ell/e)$ and $\log(2/p_{\min})\le C\ell$. Together with \Cref{lem:groupweight} this proves \Cref{eq:cost} and completes the proof of \Cref{lem:dir}.

\subsection{Error Bounds and Search Depth}\label{app:updates}
Fix a grid network $\psi$ with the guarantee of \Cref{sec:fit} and an initial space with $\|P_{L_0^\perp}V\|_{\op}\le b_0$. Every node uses $L=L_0+\ran\widehat V$, so the same bound holds for its missing projection. Rotating the columns of $V$ does not affect the operator norm. We first justify fixing columns and then prove the single-step guarantee of \Cref{lem:update}.

On a valid branch, any column $u_0$ of $R_0^{-1}$ with $\|u_0\|\ge1/\zeta$ obeys $\|Eu_0\|\le1$. The error along $u_0/\|u_0\|$ is therefore small enough to fix this combination. Rotate the active basis to include this vector, change the inputs of $\psi$ accordingly and restrict $A$ to the orthogonal complement of the fixed column. Repeat until no active columns remain or every column of $R_0^{-1}$ has norm below $1/\zeta$. In the latter case $\|R_0^{-1}\|_{\rm F}\le\sqrt r/\zeta$ implies $\lambda_{\min}(A)\ge\zeta^2/r$.

\begin{proof}[Proof of \Cref{lem:update}]
Write $m$ for the number of active columns after fixing columns. Since the node is unsuccessful, \Cref{eq:signal} rules out $m=0$. The two nets in \Cref{alg:search} cover the unit sphere and unit ball in $\R^m$, respectively, with a fixed radius $\delta$. Their sizes depend only on $r,\delta$. Both families of children are generated, regardless of which of the following two cases holds.

\textbf{Tightening.} If $\widetilde E^\top\widetilde E$ has eigenvalue at most $1/2$, the algorithm replaces $A$ by
\[
 A'=R_0^\top[(1+2\delta)\Id-\hat u\hat u^\top/2]R_0.
\]

To verify the bound, take a unit eigenvector $u$ for the small eigenvalue. The other eigenvalues are at most one by the branch invariant, so $\widetilde E^\top\widetilde E\preceq\Id-uu^\top/2$. For a grid point with $\|u-\hat u\|\le\delta$, the identity
\[
 uu^\top-\hat u\hat u^\top=(u-\hat u)u^\top+\hat u(u-\hat u)^\top
\]
bounds the change in the projection by $2\delta$ in operator norm. The allowance in the proposed update therefore covers the rounding error. Conjugating the normalized bound by $R_0$ gives $E^\top E\preceq A'$ without changing any column estimate.
\textbf{Correction.} Now suppose all eigenvalues exceed $1/2$. If $\|P_L\widetilde E\|_{\op}\ge1/4$, summing $\|\widetilde E^\top v\|^2$ over an orthonormal basis of $L$ gives $\|P_L\widetilde E\|_{\rm F}^2\ge1/16$. Since the basis has at most $2r$ vectors, one gives $\|\widetilde E^\top v\|\ge1/(4\sqrt{2r})$. Otherwise, for every unit $u$,
\[
 \|P_{L^\perp}\widetilde Eu\|^2
 =\|\widetilde Eu\|^2-\|P_L\widetilde Eu\|^2>1/2-1/16 .
\]
This verifies the hypothesis of \Cref{lem:dir}. Its useful $v$ lies in $L^\perp$. The map $P_{L^\perp}\widetilde E$ has range $S$ and all its singular values exceed $1/2$. Its transpose vanishes on $S^\perp$ and expands lengths on $S$ by a factor of at least $1/2$. Hence $\|\widetilde E^\top v\|\ge\|P_Sv\|/2\ge c/2$.

In either case there is a $v$ with $\|g_v\|=\|\widetilde E^\top v\|\ge\lambda$, where $\lambda=\min\{1/(4\sqrt{2r}),c/2\}$ for the projection guarantee $c$ of \Cref{lem:dir}. For each candidate $v$, the algorithm tries the ball net with $\delta<\lambda/2$, skipping norms below $\lambda/2$. The correction keeps all fixed columns unchanged and sets
\[
\begin{aligned}
 \widehat V_{\rm a}'&=\widehat V_{\rm a}+v\hat g_v^\top R_0,\\
 A'&=R_0^\top[(1+3\delta)\Id-\hat g_v\hat g_v^\top]R_0 .
\end{aligned}
\]
Keep the old factor $R_0$ when measuring the new error. In these coordinates, $\widetilde E_{\rm step}=(V_{\rm a}-\widehat V_{\rm a}')R_0^{-1}=\widetilde E-v\hat g_v^\top$. Since $g_v=\widetilde E^\top v$ and $\|v\|=1$, completing the square gives
\[
\begin{aligned}
 (\widetilde E_{\rm step})^\top \widetilde E_{\rm step}
 &= \widetilde E^\top \widetilde E-g_vg_v^\top+(g_v-\hat g_v)(g_v-\hat g_v)^\top\\
 &\preceq (1+\delta^2)\Id-g_vg_v^\top\\
 &\preceq (1+3\delta)\Id-\hat g_v\hat g_v^\top .
\end{aligned}
\]
The last line follows from $\|g_vg_v^\top-\hat g_v\hat g_v^\top\|_{\op}\le(\|g_v\|+\|\hat g_v\|)\|g_v-\hat g_v\|\le2\delta$ and $\delta<1$. Multiplying on the left and right by $R_0^\top,R_0$ restores the original coordinates. The learner needs only to try the grid, since at least one point lies within $\delta$ of $g_v$ and therefore passes the norm test.

\textbf{Determinant decrease.} Both updates leave the fixed columns unchanged. When tightening the bound, the eigenvalues of the bracket are $1/2+2\delta$ and $1+2\delta$ with multiplicity $m-1$ for the latter. For a correction, they are $1+3\delta-\|\hat g_v\|^2$ and $1+3\delta$ with the same multiplicities. Thus the two determinant ratios are at most
\[
 (1/2+2\delta)(1+2\delta)^{r-1},
 \qquad (1+3\delta-\lambda^2/4)(1+3\delta)^{r-1}.
\]
Both limits as $\delta\to 0$ are below one. Choose a fixed $\delta$ so the larger ratio is at most $1-\kappa_{\rm det}$ for some $\kappa_{\rm det}>0$. Both brackets dominate $b\Id$ for $b=\min(1/2,3\delta)$ since $\|\hat g_v\|\le1$. This proves positive definiteness and the claimed decrease.
\end{proof}

\begin{proof}[Completion of the proof of \Cref{thm:network}]
Immediately before an update, $\lambda_{\min}(A)\ge\zeta^2/r$ by the stopping condition for fixing columns. The lower bound $b\Id$ from the proof of \Cref{lem:update} therefore gives $\lambda_{\min}(A')\ge b\zeta^2/r$ immediately afterward.

Because fixing a column changes the dimension, we must account for its effect on the determinant separately. After rotating that column to the first coordinate, the cofactor formula gives $\det(A)(A^{-1})_{11}$ for the determinant of the remaining principal block. The multiplier is at most $r/(b\zeta^2)$, while restriction cannot decrease the smallest eigenvalue. Since at most $r$ columns can be removed, after $j$ updates we have
\[
 (b\zeta^2/r)^r\le\det A\le(1-\kappa_{\rm det})^j(r/(b\zeta^2))^r .
\]
Taking logarithms bounds the number of updates by $2r\log(r/(b\zeta^2))/\log(1/(1-\kappa_{\rm det}))$. Since $\zeta=\eta e/(1000\sqrt r)$, only the factor $e$ in this expression varies with the desired additive accuracy.

Consequently $j=O(\ell)$. Starting at the valid root, follow a valid child supplied by \Cref{lem:update} whenever the node is unsuccessful. A node with no active columns cannot be unsuccessful, since $F=0$ contradicts \Cref{eq:signal}. Choosing the depth limit above the derived bound therefore puts a successful fit in $\mathcal H$. We apply $\mathsf{Select}$ to this list with $\alpha=\eta/(8+5\eta)$.

To verify the last allocation explicitly, substitute a successful node's risk into \Cref{eq:select}. The two coefficients simplify to
\[
 \frac{1+3\alpha}{1-\alpha}(1+\eta/2)=1+\eta,\qquad
 \frac{(1+3\alpha)/2+2\alpha}{1-\alpha}
 =\frac{4+6\eta}{8+4\eta}\le1 .
\]
This explains the choice of $\alpha$ for the final selection.

\textbf{Choosing the initial space.} The choice depends on the cost of enumerating candidate subspaces. When $d\log(2+\ell)>\ell$, we can start with $L_0=\{0\}$ and $b_0=1$ because $\ell=O(d^2)$ already gives the required bound in \Cref{eq:cost}.

Otherwise we take $b_0=\ell^{-a}$ with $2a>b_1+b_2+2$ and enumerate spans of $r$ vectors from a grid of mesh $b_0/\sqrt{rd}$ in $[-1,1]^d$. The logarithm of the list size is $O(rd\log(2+\sqrt{rd}/b_0))=O(\ell)$. Rounding the columns of $V$ gives one subspace with Frobenius error at most $b_0$, and every descendant contains that subspace. Since $d\le\ell$, the bound in \Cref{eq:cost} reduces to $O(1/(e\ell))$. In both cases the constant branching factor and logarithmic depth give polynomial cost after rescaling.
\end{proof}

\section{Lower Bounds on Query Precision}\label{app:lower}

\subsection{Precision for Two Opposite Tails}\label{app:tails}
Write $L_\eps=\log(1/\eps)$.

\begin{proof}[Proof of \Cref{thm:precision}]
At fixed dimension, \Cref{thm:network} gives the upper bound for sufficiently small $\eps$. For the lower bound, keep one input-to-output path and set all other weights to zero. Positive weights on the path realize a fixed slope $a>0$ within the prescribed bounds. The first bias sets the threshold, and subsequent ReLUs pass the nonnegative signal unchanged up to scaling.

Let $f_\pm(x)=a(\pm x_1-t)_+$ and take $Y=f_\pm(X)+\zeta_0$ with independent centered noise of variance $\eps$. Choose $b_*>2(1+\eta)$ and set $t$ so that $\|f_\pm\|_2^2=b_*\eps$. This is possible by continuity for small $\eps$, and $\E Y^2=(1+b_*)\eps\le\bar B$. Independence gives
\[
 R(h)=\eps+\|h-f_\pm\|_2^2,\qquad
 \|f_+-f_-\|_2^2=2b_*\eps>4(1+\eta)\eps .
\]
Thus $\Opt=\eps$ and the balls of successful predictors, each of radius $\sqrt{(1+\eta)\eps}$, are disjoint. The laws can nevertheless agree on every query if the tolerance exceeds the probability scale of the two tails.

To compute that probability, substitute $u=t(x_1-t)$ in the Gaussian integral. This separates the density at the threshold from the size of an activation beyond it, giving
\[
 b_*\eps=\frac{a^2\phi(t)}{t^3}
 \int_0^\infty u^2\exp(-u-u^2/(2t^2))\,du.
\]
The integral tends to $2$ by domination by $u^2\exp(-u)$. Taking logarithms gives $L_\eps=t^2/2+3\log t+O(1)$, and dividing by $t^2$ makes both correction terms vanish as $t\to\infty$. Hence $t^2\sim2L_\eps$. The Gaussian tail estimate now yields
\[
 p_t=\tail(t)\sim\phi(t)/t\sim b_*\eps t^2/(2a^2)
 \sim b_*\eps L_\eps/a^2 .
\]

Couple the two laws by using the same input and noise. Their labels agree on $|X_1|\le t$, while a bounded query can differ by at most two elsewhere. The two expectations therefore differ by at most $4p_t$. If the tolerance is at least $2p_t$, the oracle can give the midpoint under either law. This remains true after each common reply, so even an adaptive learner has the same output distribution in both cases. Since the sets of successful outputs are disjoint, the success probabilities sum to at most one. We conclude that $\Lambda\ge1/(2p_t)$, and letting $b_*\to 2(1+\eta)$ from above gives
\[
 \liminf_{\eps\to 0}\eps L_\eps\Lambda\ge\frac{a^2}{4(1+\eta)} .
\]
\end{proof}

\subsection{A Width-Two Network in a Hidden Direction}\label{app:ramp}
The next result quantifies the additional precision needed to locate a rare activation when the direction is unknown.

\begin{theorem}\label{thm:joint}
For a constant $d_0$, all small $\eps$ and $d\ge d_0$, a width-two family with $W=1$, $0\le Y\le1$ and $\Opt=\eps$ forces any learner using at most $Q\ge1$ queries, even with arbitrary output, to have
\[
 \Lambda\ge\frac{c}{\eps L_\eps}
 \max\left\{1,\sqrt{\frac{d}{L_\eps\log(2Q)}}\right\}.
\]
\end{theorem}

To obtain the bound in \Cref{sec:lower}, suppose $Q$ is polynomial in $d$ and $1/\eps$. Then $\log(2Q)=O(\log(d/\eps))$ and $L_\eps=\log(1/\eps)\le\log(d/\eps)$. Using the second term in the maximum gives $\Lambda\ge c\sqrt d/(\eps\log^2(d/\eps))$, where $c$ may depend on the polynomial query bound.

We prove \Cref{thm:joint} by varying the direction while keeping the probability of activation fixed.

\begin{proof}
For a unit $v$, set $b=s/t$ with $s>0$ small, $a=b/2$ and $q_t(z)=\min(1,(z-t)_+/b)$. Let $Y=a$ with probability $q_t(v^\top X)$ and zero otherwise. The conditional mean $f_v=aq_t(v^\top X)$ is the difference of two ReLUs with coefficients $1/2$ and $-1/2$. The Bayes risk is
\[
 a^2 b\phi(t)\int_0^1 u(1-u)\exp(-su-b^2u^2/2)\,du.
\]
For fixed $s$, the integral is bounded above and below by positive constants as $t$ grows. Thus the risk is continuous and has order $\phi(t)/t^3$. As in \Cref{app:tails}, we can set it equal to $\eps$, obtaining $p_t\asymp\eps L_\eps$. The label has zero conditional variance except on the rising part of the ramp. That part has mass at most $b\phi(t)\le Cs p_t$, whereas the flat part above $t+b$ contributes $a^2$ to the squared mean at every input. Therefore
\[
 \eps\le Cs a^2p_t,\qquad \|f_v\|_2^2\ge(1-Cs)a^2p_t.
\]
To compare directions with $u^\top v\le1/2$, note that simultaneous activation requires $(u+v)^\top X>2t$. The variance of this projection is at most three, so its tail probability is at most $\exp(-2t^2/3)=o(p_t)$. Since both functions lie in $[0,a]$,
\[
 \|f_u-f_v\|_2^2\ge 2a^2p_t(1-Cs-o(1))>4(1+\eta)\eps
\]
for sufficiently small $s$ and then large $t$. A successful predictor lies within $\sqrt{(1+\eta)\eps}$ of the conditional mean. By the triangle inequality, if it succeeds for one direction, it can succeed only for directions having inner product greater than $1/2$ with that direction. This cap has measure at most $C\exp(-cd)$ by spherical concentration \citep{ledoux}. Opposite directions also give the midpoint bound.

It remains to bound how much the expectation of an arbitrary query can change when its direction rotates. For a fixed query $\varphi$ write
\[
 m(v)=\E[\varphi(X,0)]+\E[(\varphi(X,a)-\varphi(X,0))q_t(v^\top X)] .
\]
Only the ramp depends on $v$. Take a unit-speed great circle $v(\theta)$, so $v(\theta)$ and $v'(\theta)$ are orthonormal. For each fixed input the ramp is absolutely continuous along the arc. Its derivative almost everywhere is
\[
 b^{-1}v'(\theta)^\top X\,\ind{t<v(\theta)^\top X<t+b}.
\]
Its absolute value is at most $\|X\|/b$, which is integrable. We may therefore integrate over the arc and take expectations in either order. The two projections are independent standard normals, and the difference of the two query values is bounded by two. Dividing by the arc length gives
\[
 \Lip(m)\le (2/b)\E|N|\Pr(t<N<t+b)\le C\phi(t).
\]
By spherical concentration \citep{ledoux}, the median reply is legal at tolerance $\tau$ except on a fraction at most $C\exp(-cd\tau^2/\phi(t)^2)$ of directions. Fix the random seed and follow the median replies for at most $Q$ steps. Answer with the median whenever legal and with the truth otherwise. By a union bound the average success probability is at most
\[
 CQ\exp(-cd\tau^2/\phi(t)^2)+C\exp(-cd),
 \qquad \tau=1/\Lambda.
\]
The union bound is over a single sequence of queries for each seed. Up to the first illegal median reply, all directions still under consideration have produced exactly that sequence. Hence adaptivity does not enlarge the set we need to count. We can stop any transcript exceeding the resource budget.

Averaging over seeds leaves the upper bound unchanged. To allow success at least $2/3$ for every direction, its first term must be bounded below by a positive constant for large $d$. Taking logarithms and substituting $\tau=1/\Lambda$ yields
\[
 \frac{d}{\Lambda^2\phi(t)^2}\lesssim\log(2Q),
 \qquad \Lambda\gtrsim\frac{1}{p_t}
 \sqrt{\frac{d}{L_\eps\log(2Q)}} .
\]
Here $\phi(t)\asymp t p_t$ and $t^2\asymp L_\eps$. Combining this estimate with the opposite-direction bound $\Lambda\gtrsim1/p_t$ proves \Cref{thm:joint}.
\end{proof}

\section{Proof of the Proper SQ PTAS for General Halfspaces}\label{app:half}

For a boundary far from the origin, a large angle between two normals can correspond to little disagreement. We first locate an axis with small angular error weighted by the density at the boundary. At this point the first moment may be as small as the contribution from mislabeled points. To improve the axis further we use the correlation forced by replacing a Gaussian coordinate, as in \Cref{sec:gap}.

\subsection{An Initial Estimate of the Normal}

To prove \Cref{thm:half}, let $\xi_{\rm cls}=c_0\eta^2\eps$ for a sufficiently small absolute $c_0\le 1/6$. Try both constant rules and all guesses $\Gamma$ obtained by doubling from $\xi_{\rm cls}$ up to and including the first value at least one. We analyze the first guess at least $\Opt_{\rm cls}$, so $\max\{\Opt_{\rm cls},\xi_{\rm cls}\}\le\Gamma\le2(\Opt_{\rm cls}+\xi_{\rm cls})$. If a constant has error at most $(1+\eta/8)\Opt_{\rm cls}+4\xi_{\rm cls}$, the final comparison suffices. Assume henceforth that both constants fail this test.

The normal ranges over the unit sphere, and adding the endpoints $\pm\infty$ to the threshold range gives the two constants. Gaussian hyperplanes have probability zero, so dominated convergence gives continuity of the error on this compact parameter space. An optimum therefore exists and is nonconstant in the case at hand. Trying both label orientations lets us take $f=\sgn(v^\top X-t)$ with $\|v\|=1$ and $t\ge0$. Reversing the signs of labels and predictions preserves errors almost surely.

Write $p_t=\tail(t)$, $q_+=\Pr(Y=1)$ and $D_+=\{f=Y=1\}$. Since $\Opt_{\rm cls}=p_t+q_+-2\Pr(D_+)$, failure of the negative constant implies
\[
 q_+>(1+\eta/8)\Opt_{\rm cls}+4\xi_{\rm cls},\qquad \Pr(D_+)>p_t/2,\qquad
 \eta/(8+\eta)<p_t/q_+\le2,\qquad p_t>4\xi_{\rm cls} .
\]
Indeed $q_+-\Opt_{\rm cls}=2\Pr(D_+)-p_t\le p_t$. The left side exceeds both $4\xi_{\rm cls}$ and $q_+\eta/(8+\eta)$, while $\Pr(D_+)>p_t/2$ implies $p_t<2q_+$. Let $m_\xi$ be the least integer with $2^{-m_\xi}\le\xi_{\rm cls}$. Since $p_t\le\exp(-t^2/2)$, we have $t\le T_h=\sqrt{2m_\xi}$. This cutoff can be computed by repeated doubling and a square root.

\textbf{Estimating the axis from the conditional mean.} Let $z=\E[X\mid D_+]$ be the mean on the correctly classified positives. To compare $z$ with $tv$, first condition only on $f=1$. Along $v$, the conditional second moment of the excess over $t$ is bounded by a constant. Indeed $\Pr(N>t+x\mid N>t)\le\exp(-x^2/2)$ for $x\ge0$. Perpendicular to $v$, every unit projection still has second moment one. Restricting to $D_+$ keeps at least half the conditional mass. Hence for every unit $u$,
\[
 |u^\top(z-tv)|^2\le\E[(u^\top(X-tv))^2\mid D_+]
 \le2\E[(u^\top(X-tv))^2\mid f=1]\le C .
\]
Taking the supremum over $u$ bounds the norm without introducing a factor of $\sqrt d$. Thus we need no individual decisions about which positive labels are correct.

For a unit axis $\theta$ define $\beta=\|P_{\theta^\perp}v\|$ and $B_\theta=\beta\phi(t)$. The set $D_+$ is unknown. We observe the positive labels, among which $D_+$ occupies a fraction at least $p_t/(2q_+)$. The following construction uses the second moment of the positives to list possible values of their hidden subset's mean.

Let $X\sim\gamma_d$ and suppose the observable weight $w_Y=\ind{Y=1}$ satisfies $\E w_Y^2\le1$ and $q_+=\E w_Y\ge s_{\min}>0$. Fix $0<\pi_0\le1$. For an event $D$ of positive weighted mass, write
\[
 z_D=\frac{\E[w_Y X\1_D]}{\E[w_Y\1_D]} .
\]
\begin{lemma}\label{lem:meanlist}
An SQ procedure of cost polynomial in $d,1/s_{\min}$ outputs a single list of $\poly(1/s_{\min})$ points. For every event $D$ with $\E[w_Y\1_D]\ge \pi_0 q_+$, the list contains a point within $9/\sqrt{\pi_0}$ of $z_D$.
\end{lemma}
\begin{proof}
All the means lie in one ellipsoid determined by the observable second moment $\Sigma_w=\E[w_Y XX^\top]/q_+$. Indeed, Jensen's inequality for the weighted law on $D$ gives
\[
 \pi_0 z_D z_D^\top\preceq \pi_0\frac{\E[w_Y XX^\top\1_D]}{\E[w_Y\1_D]}\preceq\Sigma_w.
\]
The number of points needed to cover this ellipsoid depends on how many axes are long. For any rank-$j$ orthogonal projection $P$, Jensen and Cauchy--Schwarz give
\[
 \exp(\tr(P\Sigma_w)/8)\le q_+^{-1}(\E\exp(\|PX\|^2/4))^{1/2}=2^{j/4}/q_+.
\]
This inequality limits how many directions can matter. Write $\lambda_i(\Sigma_w)$ for the eigenvalues of $\Sigma_w$ in decreasing order. Taking logarithms and using the projection onto the top $j$ eigenvectors gives
\[
 \sum_{i=1}^j \lambda_i(\Sigma_w)\le 8\log(1/q_+)+2j\log 2 .
\]
Thus a uniform grid in the ambient space would be wasteful. We use a grid only along the axes whose second moments are large. The slack between the linear term above and the eigenvalue cutoff below also absorbs the error in estimating the matrix.

Estimate the numerator entrywise to error $cs_{\min}/d$ and the denominator to error $cs_{\min}^2/(d+1)$. The numerator lies between zero and $\Id$ in matrix order because $0\le w_Y\le1$. Division therefore gives operator error below $1/4$ for small $c$. Each entry $w_Y X_iX_j$ has second moment at most three by Cauchy--Schwarz. Clipping it at $T$ loses at most $3/T$ in expectation, so $T=6d/(cs_{\min})$ and an SQ with tolerance $cs_{\min}/(2dT)$ after rescaling suffice. Diagonalize to operator error at most $1/4$ as in \Cref{app:mom} and add $\Id$ to the diagonal, giving $\Sigma_w\preceq\widetilde\Sigma_w\preceq\Sigma_w+2\Id$.

Write $\widetilde\lambda_i=\lambda_i(\widetilde\Sigma_w)$ for the ordered eigenvalues of this upper bound. Use axes with $\widetilde\lambda_i>64$, say $j$ axes. Outside their span the mean has norm at most $8/\sqrt{\pi_0}$. Inside, $\sqrt{\pi_0} z_D$ projected onto the span belongs to the ellipsoid with semiaxes $\sqrt{\widetilde\lambda_i}$. If $j=0$, return zero. Otherwise use a grid of spacing $1/\sqrt j$ inside the ellipsoid enlarged by a factor $5/4$. It covers to distance one.

Rounding the projected point to the nearest grid point moves it by at most $1/2$ in Euclidean norm. Each semiaxis exceeds eight, so rounding keeps the point inside the enlarged ellipsoid. The same estimate puts the disjoint grid cubes inside the ellipsoid enlarged by a factor $3/2$. Dividing its volume by $j^{-j/2}$ and using the unit ball volume bound $(C/\sqrt j)^j$ gives at most $C^j\prod_{i=1}^j\sqrt{\widetilde\lambda_i}$ points.

To check the size of this list, combine the eigenvalue cutoff with the upper bound on $\widetilde\Sigma_w$. This gives
\[
 64j\le\sum_{i=1}^j\widetilde\lambda_i
 \le8\log(1/q_+)+(2\log 2+2)j .
\]
Thus both $j$ and the sum of the listed eigenvalues are $O(\log(1/q_+))$. Taking logarithms in the volume bound proves the polynomial list size. Feasible grid prefixes can be enumerated recursively since appending zeros always yields a feasible point. Dividing the grid points by $\sqrt{\pi_0}$ and adding the omitted length gives error at most $(1+8)/\sqrt{\pi_0}$.
\end{proof}

Estimate $q_+$ to within $\xi_{\rm cls}$ and skip this orientation if the estimate is below $3\xi_{\rm cls}$. Every orientation with $q_+>4\xi_{\rm cls}$ passes, and every one that passes has $q_+\ge2\xi_{\rm cls}$.

On every passing orientation, use \Cref{lem:meanlist} with $s_{\min}=2\xi_{\rm cls}$ and $\pi_0=1,1/2,\ldots$ through the first value at most $\eta/32$. On the orientation above, $p_t/(2q_+)>\eta/(16+2\eta)$. Thus a trial satisfies $p_t/(4q_+)<\pi_0\le p_t/(2q_+)\le\Pr(D_+)/q_+$. The list contains a point within $C\sqrt{q_+/p_t}$ of $z$ and therefore of $tv$. Try both unit orientations of each listed point, using any fixed axis for zero. On the branch with $\theta^\top v\ge0$, projecting the difference onto $\theta^\perp$ gives $t\beta\le C\sqrt{q_+/p_t}$. This bound also holds for the zero point because then $t\le C\sqrt{q_+/p_t}$.

If $p_t\le C_0\Gamma$ for a fixed large $C_0$, the tail ratio $\phi(t)\lesssim(1+t)p_t$ gives $B_\theta\lesssim p_t+\sqrt{p_t q_+}=O(\Gamma)$ since $q_+\le p_t+\Gamma$. Otherwise $q_+/p_t\le1+1/C_0$, so $t\beta$ is bounded by an absolute constant. Only the latter case may require an update.

\subsection{Locating the Decision Boundary}\label{app:band}

We keep the initial axes and also try to improve them. The next lemma specifies the accuracy needed before we switch to higher moments.

\begin{lemma}\label{lem:band}

Unless a constant has error at most $(1+\eta/8)\Opt_{\rm cls}+4\xi_{\rm cls}$, the search lists an axis with $B_\theta\le C\Gamma$ and $t\beta\le C/\sqrt\eta$.

\end{lemma}

\begin{proof}

Following the Gaussian moment approach of \citet{halfspace2022}, consider a band $D_I=\{\theta^\top X\in I\}$ of probability $p_I$, where $I$ is an interval. On the branch identified above, $\theta^\top v\ge0$. If $\beta=0$, the optimal threshold is on this axis already. Otherwise the notation $\Pr(D_I\mid v^\top X=t)$ refers to the Gaussian conditional law $\theta^\top X\mid v^\top X=t\sim\N((\theta^\top v)t,\beta^2)$. Split the observable moment $\E[YP_{\theta^\perp}X\1_{D_I}]$ into the contribution of $f$ and the error $\delta_I=\E[(Y-f)P_{\theta^\perp}X\1_{D_I}]$.

For $\beta>0$, put $Z=\theta^\top X$, $w=P_{\theta^\perp}v/\beta$ and $s=(t-(\theta^\top v)Z)/\beta$. Given $Z$, only the scalar $w^\top X$ enters the clean prediction. Its contribution to the conditional moment is
\[
 \E[N\sgn(N-s)]=2\int_s^\infty x\phi(x)\,dx=2\phi(s).
\]
All other perpendicular coordinates have mean zero and are independent of this prediction. To integrate the moment over the band, use the joint density of $Z$ and $v^\top X$ at the boundary. Given $Z$, the density of $v^\top X$ at $t$ is $\phi(s)/\beta$, so
\[
 2w\,\E[\1_{D_I}\phi(s)]
 =2\beta w\phi(t)\Pr(D_I\mid v^\top X=t)=2\phi(t)\Pr(D_I\mid v^\top X=t) P_{\theta^\perp}v.
\]
When $\beta=0$ the clean moment vanishes by independence. For the noise term, test against any unit vector $u\perp \theta$. Cauchy--Schwarz and independence of $u^\top X$ from the band give
\[
 |u^\top\delta_I|\le\|Y-f\|_2\sqrt{\E[(u^\top X)^2\1_{D_I}]}
 =2\sqrt{\Opt_{\rm cls} p_I}\le2\sqrt{\Gamma p_I}.
\]
Taking the supremum gives the desired norm bound.

Define $a_I=2\phi(t)\Pr(D_I\mid v^\top X=t)$. The preceding identities give

\[\E[YP_{\theta^\perp}X\1_{D_I}]=a_IP_{\theta^\perp}v+\delta_I,\qquad \|\delta_I\|\le2\sqrt{\Gamma p_I}.\]

In an orthonormal basis of $\theta^\perp$ each observed coordinate has second moment at most one. Clipping at $4\sqrt d/\xi_{\rm cls}$ loses at most $\xi_{\rm cls}/(4\sqrt d)$ per coordinate. After rescaling, tolerance $\xi_{\rm cls}^2/(16d)$ gives the same estimation error. To test the band, estimate $p_I$ within $\xi_{\rm cls}^2/400$, add this tolerance to the estimate and clip to $[0,1]$, obtaining $p_I^+$. Since $\Gamma\le2$, we have $0\le\sqrt{\Gamma p_I^+}-\sqrt{\Gamma p_I}\le\sqrt{\Gamma(p_I^+-p_I)}\le\xi_{\rm cls}/10$.

Let $\widehat m_I$ denote the moment estimate, of norm error at most $\xi_{\rm cls}$. Accept the first band with $\|\widehat m_I\|>8(\sqrt{\Gamma p_I^+}+\xi_{\rm cls})$. On acceptance, the combined error is at most $2\sqrt{\Gamma p_I}+\xi_{\rm cls}<\|\widehat m_I\|/4$. In particular $a_I>0$, and $3\|\widehat m_I\|/4\le a_I\beta\le2\phi(0)<1$. Taking the inner product with $\widehat m_I$ yields
\[
 a_I \widehat m_I^\top v
 =\|\widehat m_I\|^2-\widehat m_I^\top (\widehat m_I-a_IP_{\theta^\perp}v)
 \ge3\|\widehat m_I\|^2/4 .
\]
Since $\widehat m_I\perp \theta$, normalization increases the denominator only quadratically. With $\theta'=(\theta+\widehat m_I/4)/\|\theta+\widehat m_I/4\|$ and $x=\|\widehat m_I\|^2$, we have
\[
 (\theta')^\top v-\theta^\top v
 \ge\frac{3x/16-(\theta^\top v)x/32}{1+x/32}\ge x/32 .
\]
Therefore on this branch every accepted step increases alignment by more than $2\xi_{\rm cls}^2$. Because alignment starts nonnegative, $\beta^2=1-(\theta^\top v)^2$ never increases. Stop if no band passes or after $\lceil\xi_{\rm cls}^{-2}\rceil$ updates. Alignment cannot exceed one, so on the branch under analysis the cap cannot interrupt the updates. We impose it on all branches to bound their cost.

It remains to show that the search cannot stop too early. A band chosen around the conditional mean captures a constant fraction of the boundary distribution. The same band must also have small unconditional mass, since that mass determines the size of the noise term.

Suppose $B_\theta>C'\Gamma$. In the case that needs an update we already have $t\beta\le C$ and $\theta^\top v\ge0$. The algorithm tries all intervals whose endpoints lie on the grid of mesh $\xi_{\rm cls}^2/100$ in $[-T_h-3,T_h+3]$. We analyze the interval $I$ obtained by rounding $(\theta^\top v)t\pm\beta$. Since $\beta\ge B_\theta>C'\Gamma\ge C'\xi_{\rm cls}$, each rounding error is smaller than $\beta/2$. Thus the rounded interval contains the central interval of half-width $\beta/2$ and is contained in the one of half-width $2\beta$.

First consider the signal. Given $v^\top X=t$, the coordinate $\theta^\top X$ has mean $(\theta^\top v)t$ and standard deviation $\beta$. The inner interval therefore gives
\[
 a_I\beta=2B_\theta\Pr(D_I\mid v^\top X=t)
 \ge 2B_\theta\Pr(|N|\le1/2).
\]
The noise depends instead on the unconditional probability of the interval. Since $1-\theta^\top v=\beta^2/(1+\theta^\top v)$, each $x\in I$ satisfies
\[
 |x-t|\le2\beta+t\beta^2\le(2+C)\beta,\qquad
 \log\frac{\phi(x)}{\phi(t)}=t(t-x)-(t-x)^2/2\le (2+C)t\beta .
\]
Consequently $p_I\le C_1\beta\phi(t)=C_1B_\theta$. The combined error of the labels and the SQ estimate is at most $2\sqrt{\Gamma p_I}+\xi_{\rm cls}$. After dividing by $B_\theta$ this is at most $2\sqrt{C_1/C'}+1/C'$, while the signal divided by $B_\theta$ has a positive constant lower bound. Taking $C'$ sufficiently large therefore forces the test to pass, even with the stated upper estimate of the noise. Trying all intervals and keeping the initial axes gives an axis with
\[
 B_\theta\le C\Gamma,\qquad t\beta\le C/\sqrt\eta .
\]

\end{proof}

\subsection{Refining the Normal by Conditional Moments}\label{app:turn}

If $\beta=0$, the current axis already supports an optimal threshold. Otherwise, once we fix the projection onto this axis, the optimal rule depends on just one more Gaussian coordinate. The following argument uses that coordinate only in the analysis.

Let $Z=\theta^\top X$, $G=P_{\theta^\perp}X$ and $w=P_{\theta^\perp}v/\beta$ when $\beta>0$. Write $g^\circ=g-\E[g\mid Z]$ for conditional centering. Partition $[-2\sqrt{m_\xi},2\sqrt{m_\xi}]$ into equal intervals of width between $\xi_{\rm cls}^2/2$ and $\xi_{\rm cls}^2$, and include both tails as separate cells. Their total probability is at most $2\exp(-2m_\xi)\le2\xi_{\rm cls}^2$. These cells and the features below depend only on the current axis and the input parameters.

\begin{lemma}\label{lem:turn}

Under the bounds of \Cref{lem:band}, either some threshold on the axis has error at most $\Opt_{\rm cls}+\eta\Gamma/8$, or the learner lists a rotation decreasing $B_\theta$ by at least $c\eta^2\Gamma$. It uses moments of degree $O(\eta^{-2})$.

\end{lemma}

We prove this lemma in three steps. We approximate the optimal sign, transfer its correlation to a polynomial fitted to the labels, and extract a rotation from the gradient matrix.

\subsubsection{Approximating the Conditional Sign}\label{app:smooth}

We use a band-limited smoothing argument related to \citet{tikhonov2026}. We need both a density factor and a bound on the centered polynomial norm. Let $Z_{\rm sm}$ have the even density
\[
 K_*(y)=c_*\prod_{j=1}^\infty\operatorname{sinc}^2(y/j^{4/3}),\qquad
 \operatorname{sinc}(y)=\sin(y)/y,\quad \operatorname{sinc}(0)=1 .
\]
The product converges locally uniformly since $\sum j^{-8/3}<\infty$. The factors with $j\le(|y|/2)^{3/4}$ are at most $1/4$, giving a tail bound $C\exp(-c|y|^{3/4})$. The product before normalization is the characteristic function of a sum of two independent uniforms on $[-j^{-4/3},j^{-4/3}]$ for every $j$, all independent. The sum is bounded by $B_*=2\sum_j j^{-4/3}$ in absolute value, so $|K_*^{(i)}|\le c_*B_*^i$.

For $\delta_{\rm sm}>0$ smooth the sign by taking $g(x)=\E\sgn(x-s-\delta_{\rm sm}Z_{\rm sm})$. Conditional on $Z_{\rm sm}=y$, the two signs differ only between the two thresholds. For $|x-s|\le\delta_{\rm sm}|y|$,

\[\log(\phi(x)/\phi(s))\le\min(|s|\delta_{\rm sm}|y|,s^2/2)\le |s|^{5/4}(\delta_{\rm sm}|y|)^{3/4}.\]

Here we used $\min(A,B)\le A^{3/4}B^{1/4}$ for $A,B\ge0$. If $|s|^{5/4}\delta_{\rm sm}^{3/4}$ is sufficiently small, the density ratio absorbs at most half the decay of the kernel. Integrating over the interval and then over $y$ gives

\[\E|g(N)-\sgn(N-s)|\le 2\E|\Phi(s+\delta_{\rm sm}Z_{\rm sm})-\Phi(s)|\le C\delta_{\rm sm}\phi(s).\]

Furthermore $g'(x)=2K_*((x-s)/\delta_{\rm sm})/\delta_{\rm sm}$. The derivative bound on the kernel and Taylor's formula at zero give the following Gaussian $L^2$ remainder for degree $k\ge C/\delta_{\rm sm}^2$,

\[
 \frac{(C/\delta_{\rm sm})^{k+1}(\E |N|^{2k+2})^{1/2}}{(k+1)!}
 \le (C'/(\delta_{\rm sm}\sqrt{k+1}))^{k+1}\le\exp(-ck).
\]
These polynomials are used to prove correlation. The algorithm fits observed responses in the full polynomial space and never evaluates the infinite product.

We now choose the width so that both the approximation error and the variance reflect the mass near the boundary. This is why the preceding calculation keeps the factor $\phi(s)$.

Assume $\beta>0$, $B_\theta\le C\Gamma$ and $\beta t\le C/\sqrt\eta$ as in the refinement step. We allow a fixed error coefficient $c>0$ and choose $c_0$ sufficiently small in terms of $c$.
\begin{lemma}\label{lem:signapprox}
There is a polynomial $Q_0$ in $w^\top X$ of degree $O(\eta^{-2})$ with coefficients constant in each cell such that
\[
 \|f-Q_0\|_1\le c\eta\Gamma,\qquad
 \|Q_0^\circ\|_2^2+\|f^\circ\|_2^2\le C B_\theta .
\]
\end{lemma}
\begin{proof}
Fix $Z$. The sign changes at $s=(t-(\theta^\top v)Z)/\beta$ in the coordinate $w^\top X$. When $|s|\le D/\sqrt\eta$, apply the sign approximation of \Cref{app:smooth} with $\delta_{\rm sm}=b_{\rm sm}\eta$ and $k=\lceil C/\eta^2\rceil$. Here $D$ is a large constant and we take $b_{\rm sm}$ small enough that $|s|^{5/4}\delta_{\rm sm}^{3/4}\le D^{5/4}b_{\rm sm}^{3/4}\eta^{1/8}$ meets the density condition. The smoothing error in mean absolute value is $O(b_{\rm sm}\eta\phi(s))$. By increasing the constant in $k$, we can also bound the root mean square Taylor error by $b_{\rm sm}\eta\phi(s)$. This choice is possible because $|s|\le D/\sqrt\eta$ gives $\phi(s)\ge\phi(D/\sqrt\eta)$, whereas the Taylor error decays exponentially in $k$.

To bound the conditional variance, compare the polynomial with the majority sign at this value of $Z$. The original sign differs from that constant with probability $\tail(|s|)$, giving squared distance $4\tail(|s|)$. Since the smoothed sign takes values in $[-1,1]$, its squared difference from the original sign is at most twice their absolute difference. Adding the Taylor error by the triangle inequality, we obtain squared distance at most $C\phi(s)$ from the majority sign. The conditional variance is no larger, since the conditional mean minimizes squared distance to a constant.

For $|s|>D/\sqrt\eta$ use the majority sign itself. This has zero conditional variance and mean absolute error $2\tail(|s|)\le C\phi(s)$. To integrate, put $a_\theta=\theta^\top v$. Substituting $Z=a_\theta t+\beta y$ gives $s=\beta t-a_\theta y$ and $Z^2+s^2=t^2+y^2$. Hence for every bounded measurable $g_{\rm test}$, symmetry gives

\begin{equation}\label{eq:dis}
\E[\phi(s)g_{\rm test}(s)]=B_\theta\E g_{\rm test}(\beta t+a_\theta N).
\end{equation}

Taking the indicator of the outer range gives

\[
 \E[\phi(s)\ind{|s|>D/\sqrt\eta}]
 = B_\theta\Pr(|\beta t+(\theta^\top v)N|>D/\sqrt\eta)
 \le 2B_\theta\exp\bigl(-(D-C)^2/(2\eta)\bigr).
\]
Here $D>C$ and the last inequality uses $0\le\beta t\le C/\sqrt\eta$. By increasing $D$ we can make the exponential smaller than any fixed multiple of $\eta$ uniformly for $0<\eta\le1$. In the central range the error integrates to at most $Cb_{\rm sm}\eta B_\theta$ by \Cref{eq:dis} with $g_{\rm test}=1$. Since $B_\theta\le C\Gamma$, choosing $D$ first and then $b_{\rm sm}$ bounds the total error before averaging by $c\eta\Gamma/2$.

Average the polynomial coefficients within each cell. To bound the added error, replace $Z$ by a conditionally independent draw from the same cell while keeping the perpendicular coordinates fixed. On an interior cell the score changes by at most $\xi_{\rm cls}^2$. A sign can then change only when $|v^\top X-t|\le\xi_{\rm cls}^2$, an event of probability $O(\xi_{\rm cls}^2)$ by bounded density.

The averaging step does not require a pointwise comparison of the two polynomials at nearby values of $Z$. To see this, write $Q_{\rm raw}(Z,G)$ for the polynomial before cell averaging and $Z'$ for the resampled coordinate. Given $Z$ and $G$, the averaged value is $\E[Q_{\rm raw}(Z',G)\mid Z,G]$. Jensen's inequality and the triangle inequality give
\[
 \begin{aligned}
 \E|f(Z,G)-\E[Q_{\rm raw}(Z',G)\mid Z,G]|
 &\le \E|f(Z,G)-f(Z',G)|\\
 &\quad+\E|f(Z',G)-Q_{\rm raw}(Z',G)|.
 \end{aligned}
\]
The first term is at most twice the disagreement probability, including both outer cells. The second is precisely the original approximation error because $(Z',G)$ and $(Z,G)$ have the same law. Furthermore, averaging over $G$ commutes with averaging over $Z$ within a cell by independence. Thus centering the averaged polynomial gives the cell average of its centered version, whose $L^2$ norm can only decrease.

The averaged polynomial $Q_0$ thus incurs additional error $O(\xi_{\rm cls}^2)$. Since $\xi_{\rm cls}\le c_0\eta^2$ and $\xi_{\rm cls}\le\Gamma$, this is at most $c\eta\Gamma/2$ for small enough $c_0$. Finally, the conditional variances of the original sign and the polynomial before averaging are both at most $C\phi(s)$. Integrating with $\E\phi(s)=B_\theta$ and using the contraction just proved gives the second bound.
\end{proof}

\subsubsection{Fitting the Labels and Updating the Axis}\label{app:fit}

Fit $Y$ by its projection onto the orthonormal features $\1_{\mathcal C} H_\nu(G)/\sqrt{\Pr(\mathcal C)}$ for cells $\mathcal C$ and $|\nu|\le k$. Write $p_{\rm fit}$ for the estimated projection. Use $M[p_{\rm fit}]$ for the average of the matrices from \Cref{sec:dir} over cells, weighted by their probabilities. For any polynomial $Q_0$ in $w^\top G$ of degree at most $k$ with coefficients constant in each cell, we have

\begin{equation}\label{eq:fit}
 |\langle p_{\rm fit},Q_0^\circ\rangle|\le\sqrt{w^\top M[p_{\rm fit}]w}\,\|Q_0^\circ\|_2,\qquad
 \tr M[p_{\rm fit}]=\|p_{\rm fit}^\circ\|_2^2 .
\end{equation}

To see the averaging in \Cref{eq:fit}, let $p_{\mathcal C,j}$ be the degree-$j$ part of the fit in a cell $\mathcal C$ of probability $\Pr(\mathcal C)$. Write $Q_0^\circ=\sum_{j=1}^k b_{\mathcal C,j}H_j(w^\top G)$ in that cell. Since $Z$ and $G$ are independent, the reference measure for the Hermite basis is the same in each cell. Consequently
\[
\begin{aligned}
 |\langle p_{\rm fit},Q_0^\circ\rangle|
 &\le\left(\sum_{\mathcal C}\Pr(\mathcal C)\sum_{j=1}^k b_{\mathcal C,j}^2\right)^{1/2}
 \left(\sum_{\mathcal C}\Pr(\mathcal C)\sum_{j=1}^k
 |\langle p_{\mathcal C,j},H_j(w^\top G)\rangle_\gamma|^2\right)^{1/2}\\
 &\le \|Q_0^\circ\|_2
 \left(\sum_{\mathcal C}\Pr(\mathcal C)\sum_{j=1}^k
 \frac1j\E_\gamma[(\partial_w p_{\mathcal C,j})^2]\right)^{1/2}.
\end{aligned}
\]
The second line applies \Cref{eq:direction} before summing over degrees. This order matters because using the entire quadratic form for each degree would cost a factor of $k$ after squaring. Instead, the final sum equals $w^\top M[p_{\rm fit}]w$. The trace identity follows by averaging the squared nonconstant coefficients over cells.

\textbf{Computing the matrix by SQs.} Let $n_{\rm feat}$ be the number of cell and multi-index pairs. For total coefficient error $\delta_{\rm fit}\le1$, set $\delta_{\rm coef}=\delta_{\rm fit}/\sqrt{n_{\rm feat}}$. For a cell $\mathcal C$ put $p_{\mathcal C}=\Pr(\mathcal C)$. Interior cells have probability at least $\xi_{\rm cls}^2\phi(2\sqrt{m_\xi})/2$. Each tail contains an interval of length one next to its cutoff, giving probability at least $\phi(2\sqrt{m_\xi}+1)$. Both bounds are inverse polynomial in $1/\xi_{\rm cls}$ since $m_\xi=O(\log(1/\xi_{\rm cls}))$.

For each pair the exact coefficient is $b_{\mathcal C,\nu}=\E[Y\1_{\mathcal C}H_\nu(G)]/\sqrt{p_{\mathcal C}}$. Estimate $p_{\mathcal C}$ by an indicator query to relative error $\delta_{\rm coef}/8$. A uniform inverse polynomial lower bound follows from the preceding estimates, so the query does not need the true probability. Since $|Y|=1$ and $G$ is independent of the cell, the numerator's integrand has second moment $p_{\mathcal C}\le1$. For absolute error $\delta_{\rm num}=\delta_{\rm coef}\sqrt{\widehat p_{\mathcal C}}/2$, clip this integrand at $2/\delta_{\rm num}$ and query its rescaled value to tolerance $\delta_{\rm num}^2/4$. Clipping and estimation each cost at most $\delta_{\rm num}/2$. Dividing by $\sqrt{\widehat p_{\mathcal C}}$ costs at most $\delta_{\rm coef}/2$ in coefficient error. The denominator error costs at most $\delta_{\rm coef}/4$, since $|b_{\mathcal C,\nu}|\le1$ and $|(1+x)^{-1/2}-1|\le2|x|$ for $|x|\le1/8$.

For the analysis define $p_{\rm fit}$ by using these estimated coefficients in the \emph{true} orthonormal basis. Their Euclidean error is at most $\delta_{\rm fit}$. The learner never needs the exact cell probabilities. In each cell the gradient matrix is quadratic in the coefficients divided by $\sqrt{p_{\mathcal C}}$, so multiplying by $p_{\mathcal C}$ cancels the normalization exactly. Hermite differentiation therefore constructs the averaged matrix directly from the estimated coefficients. There are $n_{\rm feat}\le(d+1)^{O(k)}(1/\xi_{\rm cls})^{O(1)}$ pairs.

A rotation in the plane of orthonormal vectors $\theta,u$ can capture the missing projection onto $u$. Fix $0<\delta_{\rm ang}\le1/2$. We construct a single list of candidate axes in this plane, independently of $v$.

\begin{lemma}\label{lem:plane}
A list of $O(\log(2/\delta_{\rm ang}))$ unit vectors suffices. For each $v$ with $|v^\top u|\ge2\delta_{\rm ang}\|v\|$, some listed $\theta'$ satisfies
\[
 |v^\top\theta'|^2-|v^\top\theta|^2\ge\tfrac34|v^\top u|^2 .
\]
\end{lemma}
\begin{proof}
Include both axes and try both signs of $u$. For $v\ne0$ the best axis is parallel to the projection of $v$ onto the plane. Its acute or right angle $\vartheta$ with the original axis satisfies
\[
 \sin\vartheta=\frac{|v^\top u|}{\sqrt{|v^\top\theta|^2+|v^\top u|^2}}
 \ge 2\delta_{\rm ang}.
\]
The best gain is $|v^\top u|^2$. An angular error of at most $\sin\vartheta/2$ loses at most $(|v^\top\theta|^2+|v^\top u|^2)\sin^2\vartheta/4=|v^\top u|^2/4$.

Use slopes starting at $\delta_{\rm ang}$ with ratio $3/2$ up to one, including one, and also use their reciprocals. For $\vartheta\le\pi/4$, rounding $\tan\vartheta$ down costs at most $\tan\vartheta/3\le\sin\vartheta/2$ in angle. For $\vartheta>\pi/4$ round $\cot\vartheta$ down instead. The error is at most $1/3$ within the grid, and below its first point we use the perpendicular axis, with error at most $\delta_{\rm ang}$. Both bounds suffice because $\sin\vartheta\ge1/\sqrt2$ and $\sin\vartheta\ge2\delta_{\rm ang}$.
\end{proof}

\begin{proof}[Proof of \Cref{lem:turn}]
For an independent $N\sim\gamma_1$, replace $w^\top X$ by $N$ in $f$, giving $\sgn((\theta^\top v)Z+\beta N-t)$. For every fixed $N$ this is a threshold on the known axis, possibly constant. The replacement has conditional mean $\E[f\mid Z]$ even given $Z,Y$, whereas the original sign can still depend on $Y$ given $Z$. Thus the average increase in classification error is exactly $\langle Y,f^\circ\rangle/2$.

Returning to \Cref{lem:turn}, suppose all thresholds on this axis have error above $\Opt_{\rm cls}+\eta\Gamma/8$. Replacing the missing coordinate gives $\langle Y,f^\circ\rangle>\eta\Gamma/4$ as in \Cref{sec:half}. Apply \Cref{lem:signapprox} with $c\le1/16$. Subtracting the conditional mean at most doubles the mean absolute error by Jensen's inequality. Since $|Y|=1$,
\[
 \langle Y,Q_0^\circ\rangle
 \ge\langle Y,f^\circ\rangle-2\|f-Q_0\|_1
 \ge\eta\Gamma/8 .
\]

\textbf{Correlation of the fitted polynomial.} Let $p_{\rm fit}$ be the fit to $Y$ and $\Pi_k Y$ its exact orthogonal projection onto the cellwise Hermite features through degree $k$. Estimating the coefficients to total error $c\eta\sqrt{\xi_{\rm cls}}$ is enough. Indeed $Q_0^\circ$ belongs to the fitted space, so
\[
 |\langle p_{\rm fit}-Y,Q_0^\circ\rangle|
 =|\langle p_{\rm fit}-\Pi_k Y,Q_0^\circ\rangle|
 \le c\eta\sqrt{\xi_{\rm cls}}\,\|Q_0^\circ\|_2\le Cc\eta\Gamma .
\]
The last step uses $\xi_{\rm cls}\le\Gamma$ and $B_\theta\le C\Gamma$. To combine this estimate with the signed error bound $\|Y-f\|_2=2\sqrt{\Opt_{\rm cls}}$, we project onto the positive degrees, which removes the conditional mean. Consequently
\[
 \|p_{\rm fit}^\circ\|_2\le 2\sqrt{\Opt_{\rm cls}}+\|f^\circ\|_2+c\eta\sqrt{\xi_{\rm cls}}\le C\sqrt\Gamma .
\]
Substituting into \Cref{eq:fit} gives $\tr M[p_{\rm fit}]\le C\Gamma$ and $w^\top M[p_{\rm fit}]w\ge c\eta^2\Gamma^2/B_\theta$, where $w=P_{\theta^\perp}v/\beta$.

The quadratic form cannot exceed the trace, so $B_\theta\gtrsim\eta^2\Gamma$. Diagonalize as in \Cref{app:mom} to operator error at most $c\eta^2\xi_{\rm cls}$. The diagonal part remains positive semidefinite with unchanged trace. Its quadratic form along $w$ is at least $b=c'\eta^2\Gamma^2/B_\theta$ for some absolute $c'>0$, since $\xi_{\rm cls}\le\Gamma$ and $B_\theta\le C\Gamma$. Apply \Cref{lem:trace} to the span of $w$ with trace bound $C\Gamma$ and projected trace bound $b$. The list size is $O(\Gamma/b)=O(\eta^{-2})$, so the learner can use the first $\lceil C'/\eta^2\rceil$ basis vectors in decreasing diagonal order, or all if fewer, without knowing $b$. One of them satisfies

\[
 |v^\top u|^2=\beta^2|w^\top u|^2
 \gtrsim\beta^2\eta^2\Gamma/B_\theta .
\]

Since $\beta\ge B_\theta\gtrsim\eta^2\Gamma$, the last bound gives $|v^\top u|^2\gtrsim B_\theta\eta^2\Gamma\gtrsim\eta^4\Gamma^2$. In \Cref{lem:plane} we may therefore use $\delta_{\rm ang}=c\eta^2\xi_{\rm cls}$, with $c$ sufficiently small. The grid depends only on the requested accuracy. A listed rotation reduces the squared missing length to $(\beta')^2\le\beta^2-3|v^\top u|^2/4$. Consequently
\[
 \phi(t)(\beta-\beta')=\phi(t)\frac{\beta^2-(\beta')^2}{\beta+\beta'}
 \gtrsim\frac{\beta\phi(t)\eta^2\Gamma}{B_\theta}=\eta^2\Gamma .
\]
We can iterate the bound on the same branch because each successful rotation decreases $\beta$, preserving the assumption on $t\beta$. To make the depth bound explicit, suppose the initial value of $B_\theta$ is at most $C\Gamma$ as in \Cref{lem:band}. After $j$ improvements it is at most $(C-jc\eta^2)\Gamma$. As this quantity would be negative for $j>C/(c\eta^2)$, a threshold of the required accuracy must occur by depth $\lceil C/(c\eta^2)\rceil$.

\end{proof}

\subsection{Error and Cost of the Search}

For each guess and label orientation, keep the initial axes as well as the axes after the band updates. From each, branch on all listed rotations to depth $\lceil C/\eta^2\rceil$, with $C$ large enough for \Cref{lem:turn}. The learner cannot test the hypotheses of that lemma. It simply uses the same lists and depth limit everywhere and compares thresholds on every visited axis. In dimension one a single axis suffices, so the entire direction search can be skipped. Undo the label reversal, if any, before comparing candidates.

On each axis use both orientations, constants and thresholds of mesh $\xi_{\rm cls}$ in $[-T_h,T_h]$. Within this interval, rounding can change the prediction only in a strip of mass at most $\xi_{\rm cls}/\sqrt{2\pi}$. Beyond it, a constant differs from the threshold on mass at most $\xi_{\rm cls}$. Thus discretization costs at most $\xi_{\rm cls}$ in either case. Estimating the classification errors to within $\xi_{\rm cls}$ costs another $2\xi_{\rm cls}$ in selection, one error for each of the best and selected candidates. On the successful branch, the resulting excess is at most
\[
 \eta\Gamma/8+3\xi_{\rm cls}\le
 \eta\Opt_{\rm cls}/4+(3+\eta/4)\xi_{\rm cls}\le\eta\Opt_{\rm cls}+\eps .
\]
The first step uses $\Gamma\le2(\Opt_{\rm cls}+\xi_{\rm cls})$. For the last step use $\xi_{\rm cls}=c_0\eta^2\eps$ with $c_0\le1/6$ and $\eta\le1$. If a constant already meets the bound in \Cref{lem:band}, it needs no rounding. Including both score errors then gives excess at most $\eta\Opt_{\rm cls}/8+6\xi_{\rm cls}\le\eta\Opt_{\rm cls}+\eps$.

Finally the number of children per node is at most $C\eta^{-2}\log(2/(\eta\xi_{\rm cls}))$. Writing $n=\lceil C/\eta^2\rceil$ and $x=2/(\eta\xi_{\rm cls})$, use $(\log x)^n\le(n/\exp(1))^n x$. Thus the entire tree contributes a factor at most $(C/\eta)^{C/\eta^2}(1+1/\eps)^C$. The features per node have degree $O(\eta^{-2})$, so \Cref{app:fit} gives the stated bound on all three costs.

To see where independence from the additive accuracy enters, the first stage enumerates a polynomial number of starting axes, intervals and updates in $d,1/\xi_{\rm cls}$. It follows one passing interval per update and never branches on the intervals. In the second stage, the number of cells affects the cost of a fit but does not multiply the number of children. At each node the matrix can be assembled from the coefficients by Hermite differentiation in time polynomial in $d,n_{\rm feat}$ and $k$. Only the angle grid contributes a factor involving $\eps$ at every level, and its logarithmic size is precisely what the preceding inequality absorbs. Thus the power of $1/\eps$ is an absolute constant.

This completes the proof of \Cref{thm:half}.
\end{document}